\documentclass[11pt]{article}

\usepackage[margin=2.5cm]{geometry}
\usepackage{graphicx}
\usepackage{amsmath}
\usepackage{hyperref}
\usepackage{xr}
\usepackage{xr-hyper}
\IfFileExists{SI.aux}{\externaldocument[][nocite]{SI}}{\externaldocument[][nocite]{SI-labels}}
\usepackage{xcolor}
\usepackage{amssymb}
\usepackage{mathtools}  
\usepackage[utf8]{inputenc}

\usepackage{authblk} 
\title{Reservoir Computing Architectures with Rational Readouts: Enhanced Expressivity at Linear-Regression Cost}
\author[1,2]{Joel Steinegger} 
\author[1,2]{Christoph Räth\thanks{Corresponding author: \texttt{christoph.raeth@dlr.de}}}
\author[3,1,2]{Michael A. Klatt}
\affil[1]{\small German Aerospace Center (DLR), Institute for Frontier Materials on Earth and in Space, Functional, Granular, and Composite Materials, 51170 Cologne, Germany}
\affil[2]{\small Department of Physics, Ludwig-Maximilians-Universität München,\newline Schellingstr. 4, 80799 Munich, Germany}
\affil[3]{\small German Aerospace Center (DLR), Institute for AI Safety and Security,\newline Wilhelm-Runge-Str. 10, 89081 Ulm, Germany}

\date{\today}

\begin{document}
\maketitle
\begin{abstract}
Reservoir computing (RC) has emerged as a powerful machine learning
paradigm for processing time-series data from dynamical systems. RC
models have been shown to accurately forecast chaotic dynamics,
reproduce their long-term statistics, and capture a wide range of
dynamical behaviors, with the main advantage that training is
computationally highly efficient because the learning process reduces to
linear regression. This reliance on linear optimization is both one of
RC’s greatest strengths and one of its main limitations: the nonlinear
features are fixed before training, and the readout can only combine
them linearly. Here, we extend the standard RC learning paradigm by a
rational readout inspired by Padé approximants. Although the readout is
rational in the features, it can still be trained by linear regression,
so the model gains expressivity while retaining efficient
linear-regression training, the hallmark of RC. We demonstrate enhanced
short-term forecasting performance, improved reproduction of statistical
properties, and importantly, more stable long-term rollouts across a
range of architectures and nonlinear dynamical systems. 
\end{abstract}

\section{Introduction}
Arguably one of the central challenges in physics today is understanding complex systems. Although the fundamental forces of nature, as currently understood, are relatively simple, it is in most cases impossible to predict the detailed behavior of even moderately complex systems from them~\cite{anderson_more_1972}. At the heart of this challenge lies nonlinearity~%
\cite{strogatz2024}, which gives rise to phenomena such as deterministic
chaos, bifurcations, synchronization, pattern formation, self-organization
and other emergent behavior.

Forecasting nonlinear dynamical systems directly from data has a long
history~\cite{farmer1987predicting}. In recent years, machine learning methods have emerged as a powerful data-driven approach to modeling and forecasting such
systems, and can also provide insight into the mechanisms underlying their
behavior~\cite{brunton2016, panahi2025datadriven}. Among these
methods is reservoir computing (RC)~\cite{jaeger2001echo, maass2002realtime},
whose central application is the forecasting of nonlinear dynamical systems
and which has been successfully applied across a wide range of fields~%
\cite{arcomano2020machine, pandey2020reservoir, shahi2021longtime,
srinivasan2022parallel, herteux2024forecasting, li2024higher, amann2026nonlinear}. A particularly
striking example are chaotic systems, whose extremely sensitive dependence
on initial conditions makes long-term prediction fundamentally difficult,
yet for which RC has proven to be remarkably successful at forecasting and reconstructing~\cite{jaeger2004harnessing, pathak2018model,
herteux2020breaking, baur2021predicting, flynn2021multifunctionality,
gauthier2021next, roehm2021model, ma2023novel, koester2023datainformed, koeglmayr2024extrapolating,
kong2024reservoir}.

RC originated independently as echo state networks (ESNs)~\cite{jaeger2001echo} and
liquid state machines~\cite{maass2002realtime}. These early architectures combine a fixed,
randomly initialized recurrent neural network, the reservoir, with a trained
linear readout. More recently, in pursuit of greater interpretability, even
faster training, and fewer hyperparameters, alternative ways of constructing
the feature vector have been proposed, including next-generation reservoir
computing (NGRC)~\cite{gauthier2021next} and minimal reservoir computing~\cite{ma2023novel}. Other research directions employ physical systems as reservoirs~%
\cite{tanaka2019recent, marcucci2020theory}, including photonic and optoelectronic systems~%
\cite{larger2012photonic, paquot2012optoelectronic,
vandoorne2014experimental, mccaul2025unwrapping}, spintronic devices~\cite{torrejon2017neuromorphic},
quantum systems~\cite{fujii2021quantum, martinezpena2021dynamical,
steinegger2025predicting}, and memristive hardware~\cite{du2017reservoir,
moon2019temporal,milano2022materia,yoo2024efficient}.

All of these RC variants are built on the same underlying idea: for each time
step of the observed dynamical system, the model provides a feature vector that depends nonlinearly on the current input and
its past. How this dependence is realized varies between RC architectures, but
all of them share a final linear output layer. Since only this layer is
trained, no backpropagation through time is required, which avoids the
vanishing- and exploding-gradient problems~\cite{bengio1994learning, pascanu2013difficulty} and enables fast, computationally
efficient training by linear regression. This reflects what can be viewed as the central idea of RC: training a machine learning model is reduced to a simple linear regression over a rich, fixed function dictionary, namely the reservoir features. While this yields the advantages
discussed above, it also comes with a limitation: the expressivity of the model
is bounded by the richness of this fixed representation, since the readout can
only combine the given features linearly.

Here, we introduce a modification that extends the functional expressivity of a given reservoir architecture by replacing the conventional linear readout layer with a rational readout inspired by Padé approximants~\cite{baker1996pade}. Like the linear readout, the rational readout can still be trained in
closed form by linear regression. This extension can be viewed as a generalization of the standard linear readout: it includes all linear combinations of reservoir-state features as a special case. The rational readout is therefore strictly more expressive than the
linear one. Linearizing the rational fitting problem is a long-established technique dating back to transfer-function fitting in control engineering~\cite{levy1959complex}. In a different context, it has also been adapted to variants of the SINDy algorithm~\cite{rational_sindy1,rational_sindy2}, a sparse-regression approach for identifying governing equations of dynamical systems from data.

\begin{figure}[h]
	\centering
    \includegraphics[width=\linewidth]{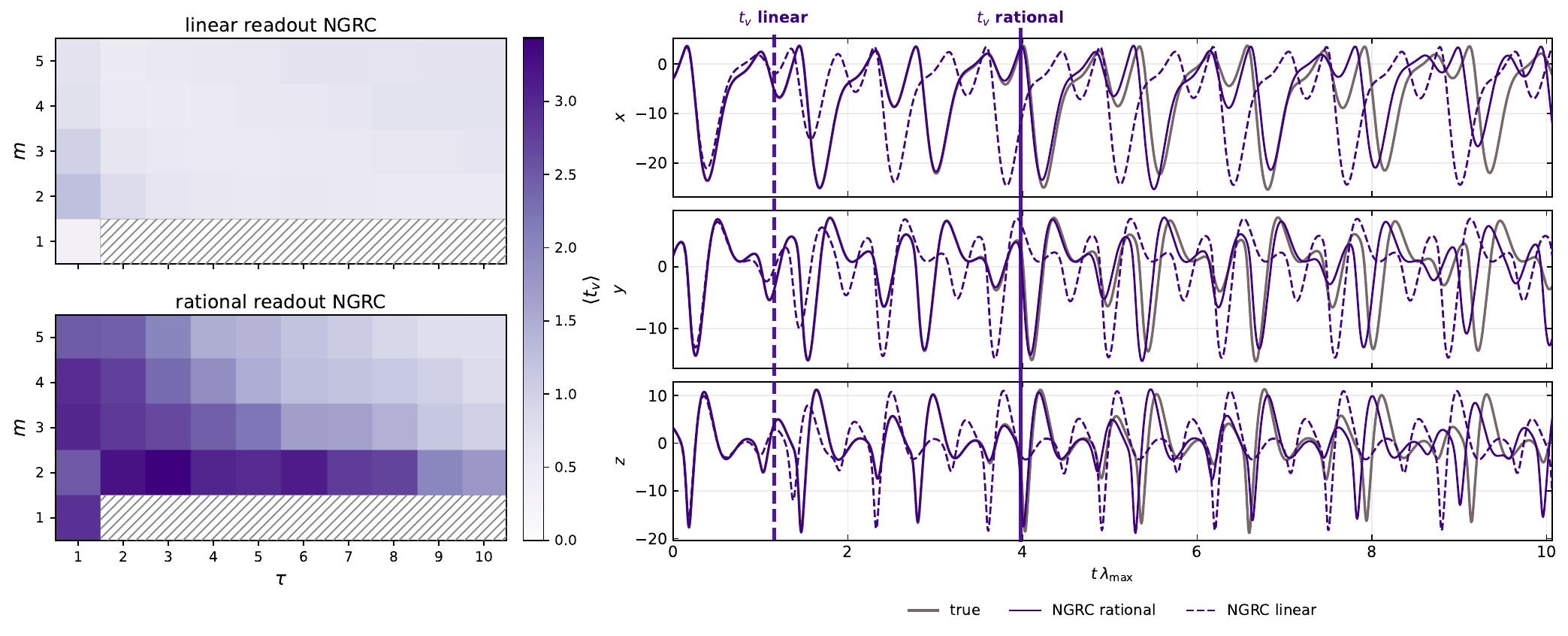}
    \caption{Forecasts of the WINDMI system with NGRC using a linear and a rational readout.
    \textbf{Left:} the mean forecast horizon $\langle t_v \rangle$ (in Lyapunov
    times and averaged over 100 test trajectories) for each combination of embedding dimension $m$ and delay $\tau$, using
    NGRC with polynomial order~3 and a linear readout (top) or a rational readout
    (bottom). Each cell shows the best mean forecast horizon found in the grid search over the
    regularization parameters ($\beta$ for the linear readout;
    $\beta_{\mathrm{num}}$ and $\beta_{\mathrm{den}}$ for the rational
    readout). 
    \textbf{Right:} representative example (closest to the mean in Fig.~\ref{fig:FH_3D}) forecasts made with the best-performing model ($m, \tau$ and regularization parameters) of each
    readout type. Shown are the true trajectory (gray) and the
    autonomous predictions with rational readout (solid purple) and linear readout
    (dashed purple) for the components $x$, $y$ and $z$ against time in Lyapunov times.}

    \label{fig:windmi_ngrc}
\end{figure}

Our learning framework yields more expressive models without modifying the reservoir itself; only the readout and its training change. This makes it applicable to any RC architecture, including physical reservoirs whose hardware cannot easily be altered. In this work, we demonstrate the approach for three architectures: ESNs, NGRC, and minimal RC. 
In the following, we first introduce the new learning framework in detail. The linear readout is contained in it as the special case of vanishing denominator coefficients, and our training recovers the ridge-regression solution of the linear readout in the limit of strong regularization of the denominator (proof in the Supplementary Information). To illustrate the practical benefit of this approach, we compare the rational
and the linear readout for three RC architectures and three prototypical
three-dimensional chaotic systems. In all cases, the rational readout yields longer mean forecast horizons and reproduces the statistical properties of the underlying systems within natural variability at least as well as, and often significantly better than, the linear readout; an example is shown in Fig.~\ref{fig:windmi_ngrc}. Finally, we consider two
more challenging tasks: forecasting a partially observed system, whose full
state is not accessible to the RC, and forecasting a high-dimensional
spatiotemporally chaotic system. In both cases, the rational readout
improves both short- and long-term predictions.
\section{Results}
\subsection{\label{sec:reservoir}From linear to rational readouts}
\begin{figure}[h]
    \centering
    \begin{minipage}[b]{0.42\linewidth}
        \centering
        \includegraphics[width=\linewidth]{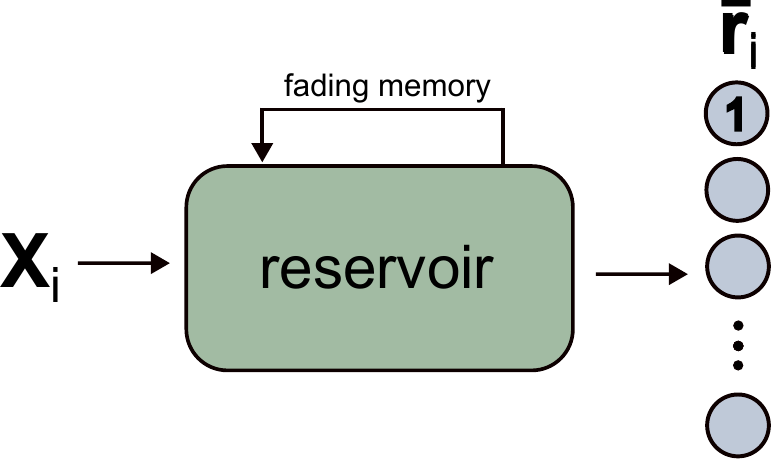}
    \end{minipage}\hfill
    \begin{minipage}[b]{0.52\linewidth}
        \centering
        \includegraphics[width=\linewidth]{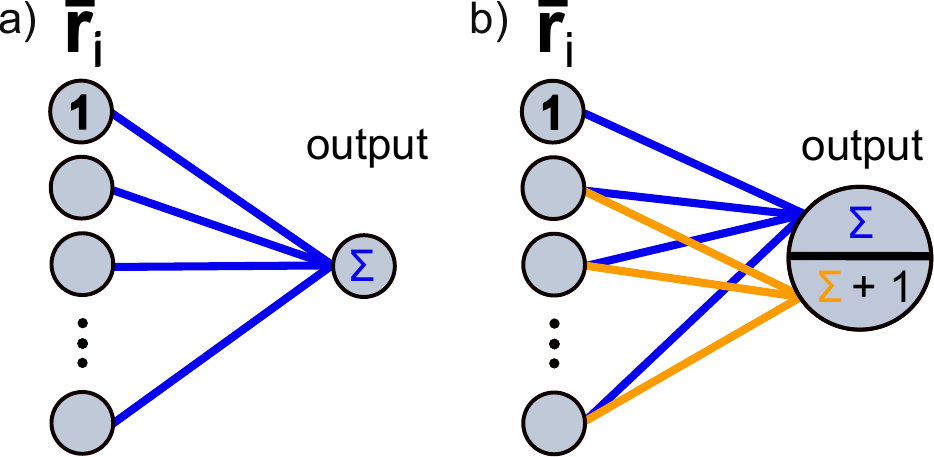}
    \end{minipage}

    \medskip

    \begin{minipage}[t]{0.42\linewidth}
        \caption{Schematic of the reservoir computing pipeline at step $i$. The
        input/state $x_i$ is coupled into the reservoir, which retains a fading
        memory of past inputs and produces the reservoir feature vector
        $\bar{r}_i$.}
        \label{fig:reservoir-schematic}
    \end{minipage}\hfill
    \begin{minipage}[t]{0.52\linewidth}
        \caption{Schematic of a) the standard linear readout and b) the new
        rational readout for a one-dimensional output.}
        \label{fig:readout-schematic}
    \end{minipage}
\end{figure}

Virtually all reservoir computing variants are built around a common underlying idea. Given a $d$-dimensional time series $\mathbf{X}=(\mathbf{x}_0,\dots,\mathbf{x}_n)$, $\mathbf{x}_i\in\mathbb{R}^d$, at each time step $i$ the system's state $\mathbf{x}_i$ is coupled into the reservoir. The reservoir's dynamics then produce the features of the reservoir $\mathbf{r}_i\in\mathbb{R}^N$, which depends nonlinearly on both the current state $\mathbf{x}_i$ and the reservoir's own memory of the past of the dynamical system (due to the fading memory property). 
A constant (bias) entry is prepended to the reservoir feature vector, giving the full $N+1$-dimensional reservoir feature vector
$\bar{\mathbf{r}}_{i} \coloneqq (1,\mathbf{r}_{i})$. A sketch of the general RC framework is presented in Fig.~\ref{fig:reservoir-schematic}. 
In the following, we consider three architectures (ESN, NGRC and minimal RC) defined in the method section, but for now, we develop the rational learning paradigm for a general RC setup.

In this work, we restrict ourselves to forecasting tasks, in which the goal is to learn the autonomous flow of a dynamical system. Our learning paradigm, however, generalizes to more general RC settings, such as forecasting with exogenous inputs or parameter-aware setups. From a training trajectory of the $d$-dimensional
dynamical system to be forecast, we collect the feature vectors of the $T$ training samples, $i=1,\dots,T$, into the
feature matrix
$\bar{\mathbf{R}}=(\bar{\mathbf{r}}_{1},\dots,\bar{\mathbf{r}}_T)
\in\mathbb{R}^{(N+1)\times T}$. The training samples are preceded by a
warm-up, which is not part of the data set. Depending on the
architecture, this warm-up either removes the initial transient of the
reservoir (ESN, minimal RC) or provides the time-delayed states required
to form the first feature vector (NGRC). Recall that
$\bar{\mathbf{r}}_{i}$ is built from the states up to $\mathbf{x}_i$. The
corresponding targets form $\mathbf{Y}\in\mathbb{R}^{d\times T}$, with entries $y_{j,i}$.
In its general form, a readout map $\hat{\mathbf f}$ is then trained to map the reservoir feature vector to the next state of the dynamical system,
\begin{equation}
    \mathbf{Y}=(\mathbf{x}_{2},\dots,\mathbf{x}_{T+1}),
    \qquad
    \mathbf{x}_{i+1}=\hat{\mathbf f}(\bar{\mathbf{r}}_{i}).
    \label{eq:integrator}
\end{equation}
In this work, following \cite{gauthier2021next}, we do not train the readout on the next state
itself (except in the high-dimensional example in Sec.~\ref{sec:high_dim}) but on the increment between consecutive states,
$\Delta\mathbf{x}_{i}=\mathbf{x}_{i+1}-\mathbf{x}_i$. This corresponds to an
Euler-like integration step, with the step size absorbed into $\hat{\mathbf f}$:
\begin{equation}
    \mathbf{Y}=(\Delta\mathbf{x}_{1},\dots,\Delta\mathbf{x}_T),
    \qquad
    \mathbf{x}_{i+1}=\mathbf{x}_i+\hat{\mathbf f}(\bar{\mathbf{r}}_{i}),
    \label{eq:delta-integrator}
\end{equation}
so that $y_{j,i}=\Delta x_{j,i}$ in Eq.~\eqref{eq:cross-mult}. 
To forecast the system, we run the trained model autoregressively: each predicted state is fed back to construct the next feature vector, so that the trained map becomes an autonomous discrete-time dynamical system.

\subsubsection{Linear readout}
The standard readout map $\hat{\mathbf f}$ is a trained linear map of the feature vector, given by
\begin{equation}
    \hat{\mathbf f}(\bar{\mathbf{r}}_{i})=\mathbf{W}_{\mathrm{out}}\,\bar{\mathbf{r}}_{i},
    \qquad \mathbf{W}_{\mathrm{out}}\in\mathbb{R}^{d\times (N+1)}.
    \label{eq:ngrc-readout}
\end{equation}

Fig.~\ref{fig:readout-schematic} a) schematically illustrates the linear readout layer for a one-dimensional output.
Because Eq.~\eqref{eq:ngrc-readout} is linear in $\mathbf{W}_{\mathrm{out}}$, all $d$ output components share one design matrix, the feature matrix $\bar{\mathbf{R}}\in\mathbb{R}^{(N+1)\times T}$ of the $T$ training samples, with targets $\mathbf{Y}\in\mathbb{R}^{d\times T}$, so $\mathbf{W}_{\mathrm{out}}$ can be obtained via linear regression. A very common choice, which we also employ here, is ridge (Tikhonov-regularized) regression~\cite{tikhonov1963solution,
hoerl1970ridge},
\begin{equation}
    \mathbf{W}_{\mathrm{out}}=\mathbf{Y}\bar{\mathbf{R}}^{\mathsf T}
    \big(\bar{\mathbf{R}}\bar{\mathbf{R}}^{\mathsf T}+\beta\mathbf{I}\big)^{-1},
    \label{eq:ngrc-wout}
\end{equation}
with a single regularization parameter $\beta$ and $\mathbf{I}$ the
$(N+1)\times(N+1)$ identity matrix. Equation~\eqref{eq:ngrc-wout} is
solved once for the entire output vector.
\subsubsection{Rational readout}
\label{sec:pade-ngrc}

Here, we propose to replace the linear readout map (the standard learning paradigm of RC) of Eq.~\eqref{eq:ngrc-readout} with a
componentwise rational function of the same feature vector
$\bar{\mathbf{r}}_{i}$. For each output dimension $j=1,\dots,d$, the
predicted increment is the ratio of two linear combinations,
\begin{equation}
    \hat f_j(\bar{\mathbf{r}}_{i})=
    \frac{\mathbf{a}_j^{\mathsf T}\bar{\mathbf{r}}_{i}}
         {1+\mathbf{c}_j^{\mathsf T}\mathbf{r}_{i}},
    \qquad \mathbf{a}_j\in\mathbb{R}^{ N+1},\;\;\mathbf{c}_j\in\mathbb{R}^{N}.
    \label{eq:pade-readout}
\end{equation}

The numerator acts on the
full feature vector $\bar{\mathbf{r}}_{i}=(1,\mathbf{r}_{i})$, including
the bias entry, whereas the denominator acts only on the bias-free dictionary
$\mathbf{r}_{i}$. The rational readout layer is schematically illustrated in Fig.~\ref{fig:readout-schematic} b) for a one-dimensional output. 
For $\mathbf{c}_j=\mathbf{0}$, the rational readout
reduces exactly to the linear readout of Eq.~\eqref{eq:ngrc-readout}, whereas for $\mathbf{c}_j\neq\mathbf{0}$ it is in general not a linear function of the features, so
our rational readout is a strict generalization of the linear readout paradigm. 

Equation~\eqref{eq:pade-readout} is nonlinear in $(\mathbf{a}_j,\mathbf{c}_j)$,
so it cannot be fitted with the single closed-form solution of
Eq.~\eqref{eq:ngrc-wout}. To retain the closed-form, regression-based training
that makes reservoir computing efficient, we use the standard equation-error linearization of rational least squares~\cite{levy1959complex}: requiring that the prediction $\hat f_j(\bar{\mathbf{r}}_i)$ of
Eq.~\eqref{eq:pade-readout} equals the target $y_{j,i}$ and multiplying by the denominator yields a relation that is
linear in $(\mathbf{a}_j,\mathbf{c}_j)$ and can then be solved by
(regularized) linear least squares: 
\begin{equation}
    y_{j,i}\big(1+\mathbf{c}_j^{\mathsf T}\mathbf{r}_i\big)
    =\mathbf{a}_j^{\mathsf T}\bar{\mathbf{r}}_i
    \;\;\Longleftrightarrow\;\;
    \mathbf{a}_j^{\mathsf T}\bar{\mathbf{r}}_i
    -y_{j,i}\,\mathbf{c}_j^{\mathsf T}\mathbf{r}_i = y_{j,i}.
    \label{eq:cross-mult}
\end{equation}
Stacking numerator and denominator coefficients into
$\boldsymbol\theta_j=(\mathbf{a}_j;\mathbf{c}_j)\in\mathbb{R}^{2N+1}$ and
defining, for every training sample, the augmented feature vector
\begin{equation}
    \mathbf{m}_{j,i}=\big(\bar{\mathbf{r}}_i;\,-y_{j,i}\,\mathbf{r}_i\big)\in\mathbb{R}^{2N+1},
    \label{eq:augmented-feature}
\end{equation}
Eq.~\eqref{eq:cross-mult} becomes the linear system
$\boldsymbol\theta_j^{\mathsf T}\mathbf{m}_{j,i}=y_{j,i}$ for
$i=1,\dots,T$.

Collecting the $\mathbf{m}_{j,i}$ column-wise into
$\mathbf{M}_j\in\mathbb{R}^{(2N+1)\times T}$, we solve this system in the regularized least-squares sense by ridge regression, analogous to Eq.~\eqref{eq:ngrc-wout} but now with
independent regularization parameters $\beta_{j,\mathrm{num}}$ and
$\beta_{j,\mathrm{den}}$ for the numerator and denominator blocks of output dimension $j$,
\begin{equation}
    \boldsymbol\theta_j^{\mathsf T}=
    \mathbf{y}_j\mathbf{M}_j^{\mathsf T}
    \big(\mathbf{M}_j\mathbf{M}_j^{\mathsf T}+\boldsymbol\Gamma_j\big)^{-1},
    \qquad
    \boldsymbol\Gamma_j=
    \begin{pmatrix}\beta_{j,\mathrm{num}}\mathbf{I}_{N+1} & \mathbf{0}\\[2pt]
                    \mathbf{0} & \beta_{j,\mathrm{den}}\mathbf{I}_{N}\end{pmatrix},
    \label{eq:pade-solve}
\end{equation}
with $\mathbf{y}_j$ the $j$-th row of $\mathbf{Y}$. Because $\mathbf{M}_j$ contains the targets $y_{j,i}$, the coefficients $\boldsymbol\theta_j$ are a nonlinear function of $\mathbf{y}_j$, so Eq.~\eqref{eq:pade-solve} has to be solved separately for every output dimension $j$, whereas Eq.~\eqref{eq:ngrc-wout} yields all $d$ rows of $\mathbf{W}_{\mathrm{out}}$ at once. Therefore, the additional training cost of the rational readout grows approximately linearly with the dimension $d$ of the system (see SI). The $d$ independent problems can be trivially parallelized, which substantially reduces the additional training time.
In this work, we restrict our hyperparameter search to regularization strengths that are the same for all output dimensions, $\beta_{j,\mathrm{num}}=\beta_{\mathrm{num}}$ and $\beta_{j,\mathrm{den}}=\beta_{\mathrm{den}}$. 
Additionally, we prove that in the limit $\beta_{\mathrm{den}} \to \infty$, our training, recovers the solution of the standard linear readout trained via ridge regression with, regularization parameter $\beta_{\mathrm{num}}$; see SI.

\subsection{Forecasting of prototypical three-dimensional chaotic systems}
In the following, we compare the linear and the rational readout for three
different RC architectures (ESN, NGRC and minimal RC) in forecasting three
prototypical three-dimensional synthetic chaotic systems: the Lorenz \cite{lorenz1963deterministic}, R\"ossler \cite{roessler1976equation} and
WINDMI \cite{ sprott2003chaos} systems. For each architecture, we evaluate a predefined set of
hyperparameter configurations, using the same configurations for both
readouts. For each configuration, the regularization parameter of the linear
readout is optimized by a one-dimensional grid search, and the two
regularization parameters of the rational readout by a two-dimensional grid
search. Each model is trained and tested on 100 independent pairs of training
($T = 5000$) and test trajectories, and the mean forecast
horizon (Sec.~\ref{sec:methods}) is computed over these realizations. For each
RC architecture, chaotic system and readout separately, we select the
hyperparameter configuration (including its optimized regularization
parameters) with the largest mean forecast horizon and evaluate its short- and
long-term prediction properties on 100 new, independent pairs of training and
test trajectories, forecasting $50{,}000$ time steps for each test trajectory.
The governing equations of the systems, the hyperparameter configurations and
the complete results of the hyperparameter optimization are given in the SI.

\begin{figure}[h]
	\centering
    \includegraphics[width=\linewidth]{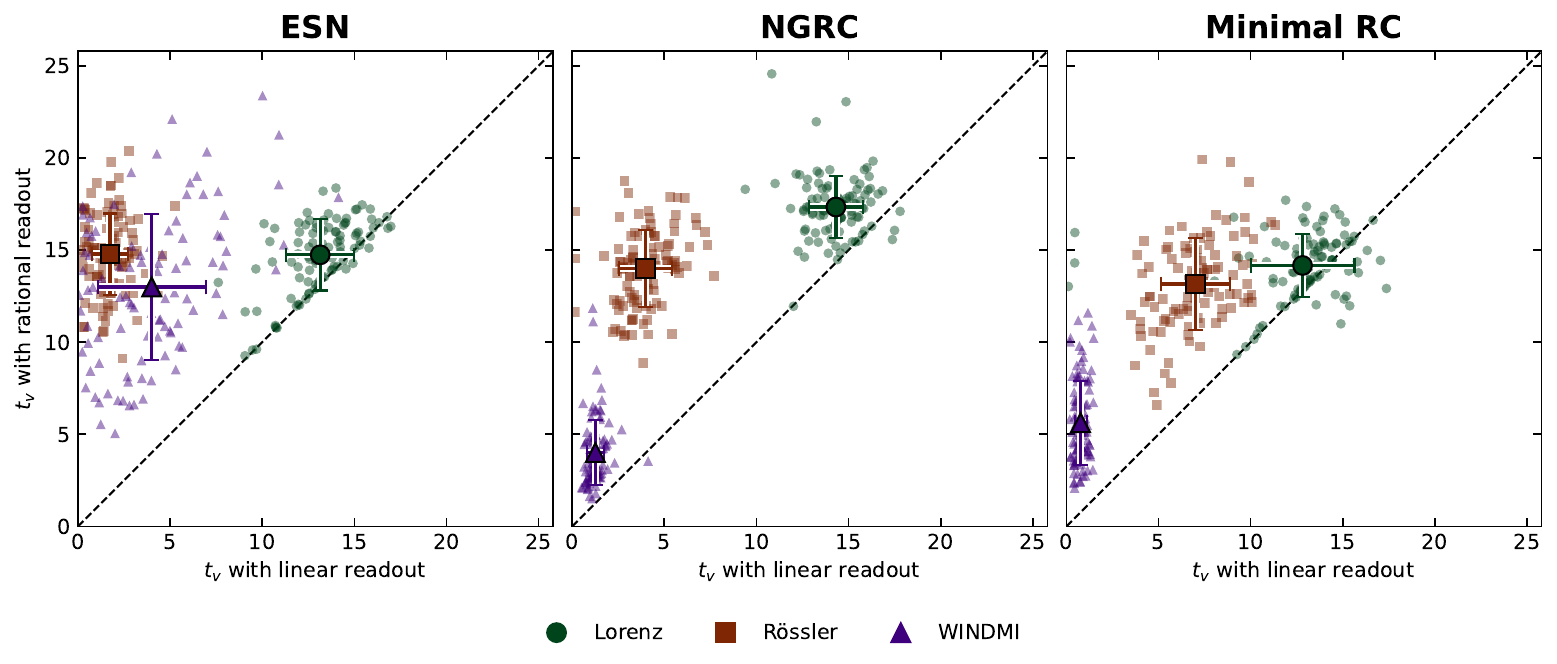}
    \caption{Forecast horizon $t_v$ in Lyapunov times of the forecasts with a rational readout versus
a linear readout, for the ESN (left), NGRC (middle) and Minimal RC (right).
Each small marker is one run of 100 runs per system, evaluated with both
readouts (for the same training and test data); colors and markers distinguish the Lorenz (green circles), Rössler
(orange squares) and WINDMI (purple triangles) systems. The dashed line marks
$y = x$: runs above it reach a longer forecast horizon with the rational readout.
Large markers with error bars give the mean $\pm$ one standard deviation of the
forecast horizon for each readout.}
    \label{fig:FH_3D}
\end{figure}

The best models found with a rational readout clearly outperform those with a
linear readout for all three systems. This is shown in Fig.~\ref{fig:FH_3D},
which compares, for each architecture and system, the forecast horizon $t_v$
obtained with the linear readout ($x$-axis) and with the rational readout
($y$-axis) for each of the 100 realizations, i.e., pairs of training and test
trajectories. The large markers with error bars indicate the mean $\pm$ one
standard deviation over all realizations. Points above the diagonal correspond
to realizations in which the rational readout achieves a longer forecast
horizon than the linear readout. For all architectures and systems, the vast majority of realizations lie above
the diagonal, the mean forecast horizon is larger, and catastrophic failures,
i.e., forecasts that diverge almost immediately, occur only with the linear
readout.

\begin{figure}[h!]
	\centering
    \includegraphics[width=\linewidth]{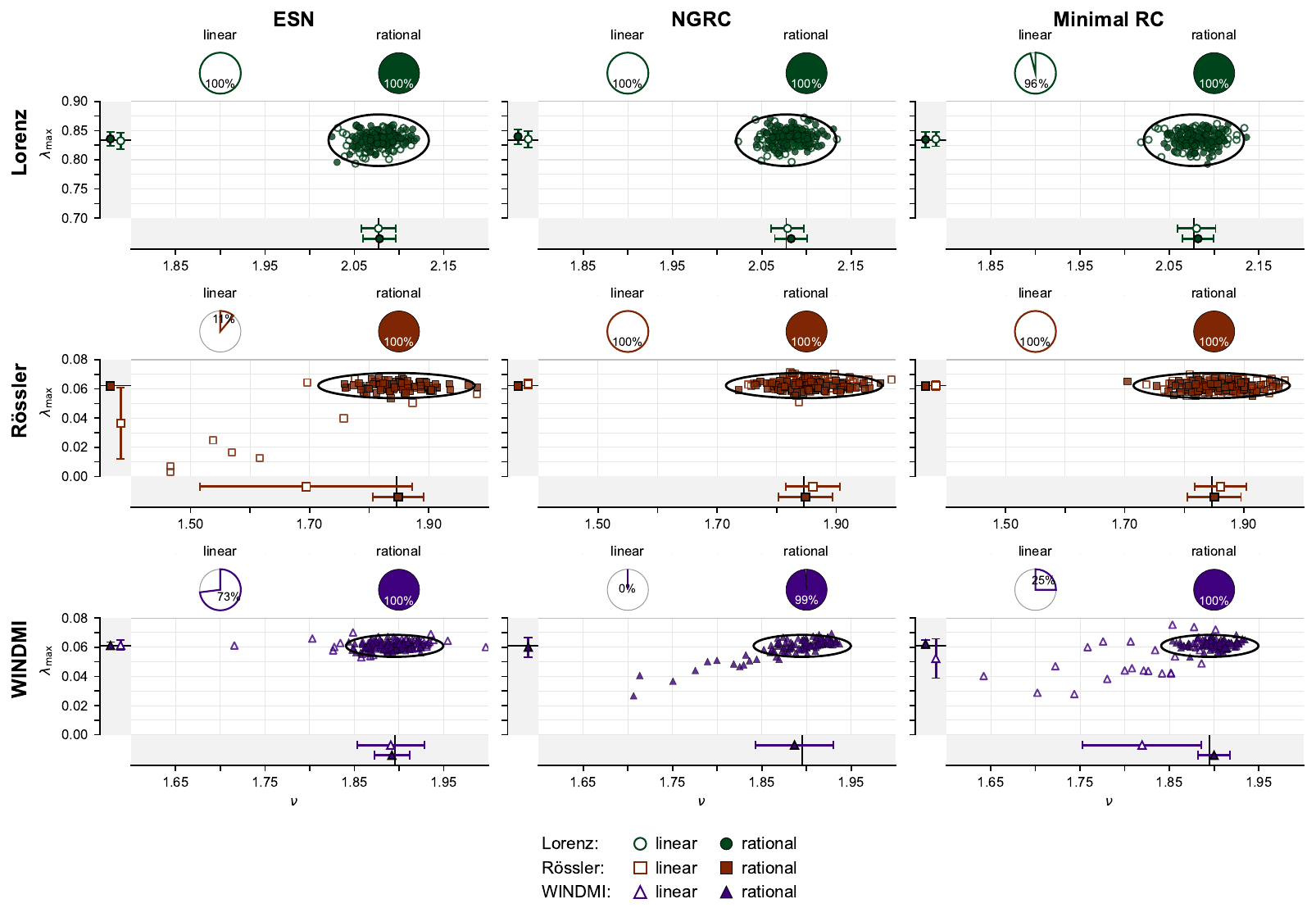}
    \caption{Long-term climate of the autonomous predictions: largest Lyapunov
exponent $\lambda_{\max}$ versus correlation dimension $\nu$ of the predicted
attractors for the Lorenz (top), Rössler (middle) and WINDMI (bottom) systems,
using the ESN (left), NGRC (middle) and Minimal RC (right). Each marker is one
run whose prediction remains chaotic; open markers denote the linear readout,
filled markers the rational readout. The black ellipse marks the
mean $\pm 3\sigma$ of the true system. The shaded strips below and to the left
of each panel show the mean $\pm$ one standard deviation of $\nu$ and
$\lambda_{\max}$ for the linear (hollow) and rational readout (solid), with the
true mean indicated by a black line. The pie charts above each panel give the
share of runs whose prediction is chaotic for the linear (left) and rational
(right) readout; the empty part corresponds to non-chaotic predictions
(e.g., fixed points, periodic orbits or divergence). }
    \label{fig:climate_3D}
\end{figure}

We further evaluate the long-term climate of the predicted trajectories, i.e.,
how well the statistical properties of the dynamical systems are reproduced
over long times. First, we check whether a prediction remains chaotic over all
$50{,}000$ predicted time steps or whether it eventually becomes periodic,
converges to a fixed point, or diverges from the attractor; we refer to these
three cases collectively as non-chaotic. The pie charts in
Fig.~\ref{fig:climate_3D} show the resulting fractions. With the rational
readout, all predictions remain chaotic except for a single trajectory (NGRC,
WINDMI), whereas the linear readout yields a substantial fraction of
non-chaotic predictions, in particular for WINDMI with all three architectures
and for R\"ossler with the ESN. The rational readout thus yields markedly more
stable autonomous predictions for these systems.

For the predictions that remain chaotic, we estimate the largest Lyapunov
exponent and the correlation dimension (Sec.~\ref{sec:methods}) and compare them
with the values obtained from the true trajectories
in Fig.~\ref{fig:climate_3D}. A similar picture emerges as for the short-term
prediction: the rational readout reproduces the climate of the systems at least
as well as the linear readout, and in several cases considerably better. Note
that this comparison includes only chaotic predictions, so the linear readout is
evaluated on a subset from which its failed predictions have already been
removed; the comparison is therefore conservative with respect to the advantage
of the rational readout. The mean and standard deviation of the forecast horizon for each
combination of architecture, system and readout and the corresponding climate
measures are listed in Tables~\ref{tab:fh} and~\ref{tab:climate} of the SI.

\subsection{Prediction of partially observed systems}
In the following we restrict the analysis to NGRC and focus on the comparison between the linear and the rational readout. NGRC is well suited for this purpose: its feature space is deterministic and interpretable, its training is computationally inexpensive, and, already with a linear readout, it performs well on the forecasting tasks considered below. It therefore constitutes a strong baseline for assessing the benefit of the rational readout on more complex tasks. 
We further consider tasks in which the underlying dynamical system evolves according to its full governing equations, but the reservoir has access only to a prescribed observable of the state. The reservoir is trained on this observable alone and is subsequently operated autonomously, without access to the full state or any additional information about the system's evolution.

As an example, we simulate two coupled nonlinear optical Kerr cavities, one of which is externally driven (see the SI and ~\cite{yelosarrion2022selfpulsing, maes2009selfpulsing} for details). The dynamics are governed by a four-dimensional system, given by the real and imaginary parts of the complex amplitudes $a_1$ and $a_2$ of the intracavity light fields. Since the system is multistable, with a chaotic attractor coexisting with steady and periodic states, we restrict ourselves to trajectories on the chaotic attractor. To mimic a physical measurement setup, only $\lvert a_1 \rvert^2$ and $\lvert a_2 \rvert^2$, which are proportional to the light intensities inside the two cavities, are observed. This reduces the observed state to two dimensions and discards the phases of the fields.

With the best found hyperparameters, NGRC with the linear readout achieves a mean forecast horizon of $\langle t_v \rangle= 7.94$ with standard deviation $2.08$ Lyapunov times, whereas the rational readout reaches $\langle t_v \rangle = 13.24$ with standard deviation $2.82$ Lyapunov times (we use $\lambda_{\max} = 0.448$, computed from the governing equations). The rational readout thus again yields a substantially longer forecast horizon. This is true not only for the average but
also for 99 of the 100 pairs of training and test trajectories.

\begin{figure}[h]
	\centering
    \includegraphics[width=\linewidth]{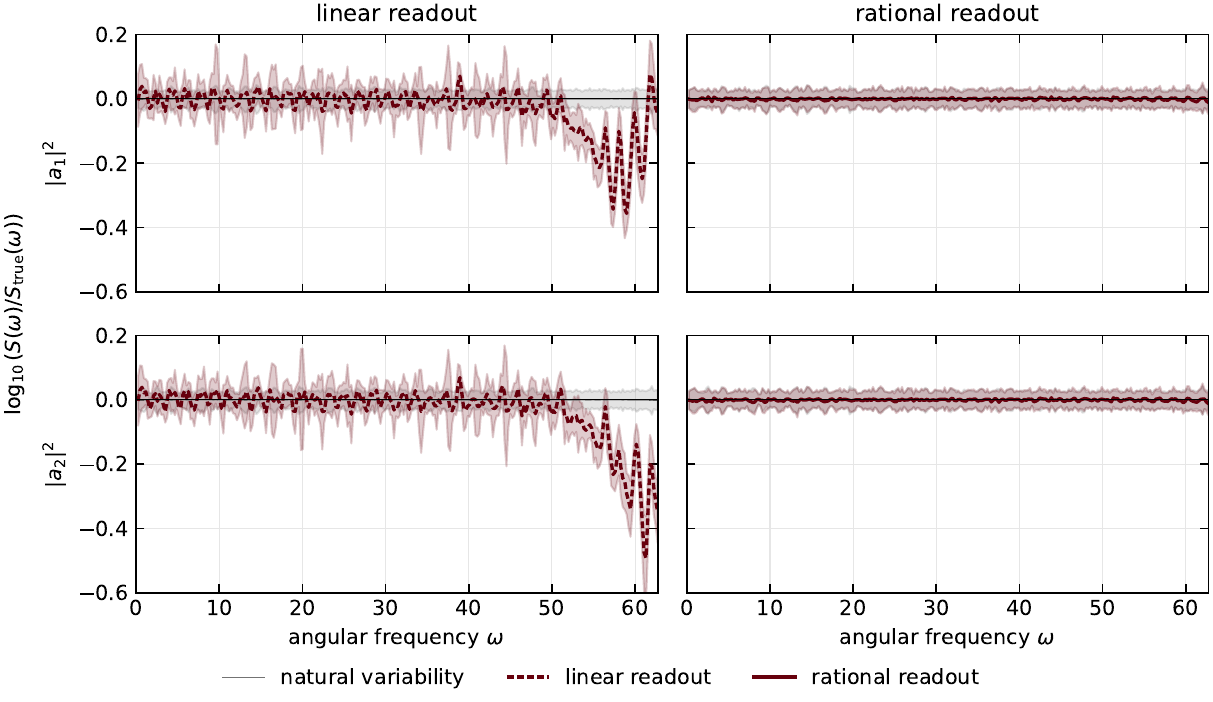}
    \caption{Power spectra of the autonomous predictions for the Kerr dimer,
shown as the deviation $\log_{10}\!\left(S(\omega)/S_\mathrm{true}(\omega)\right)$
from the mean spectrum $S_\mathrm{true}$ of the true trajectories. Rows show
the two intracavity intensities $|a_1|^2$ and $|a_2|^2$; columns show the
linear (left, dashed) and rational readout (right, solid). Lines and shaded
regions give the mean and standard deviation over all predictions that remain
chaotic. The gray band shows the natural variability of the true system,
obtained by comparing each true trajectory with the mean spectrum of the
remaining ones. }
    \label{fig:PS_kerr}
\end{figure}

For the long-term statistics, we consider only predictions that remain chaotic:
98 of 100 for the linear readout and all 100 for the rational readout.
Fig.~\ref{fig:PS_kerr} shows the deviation
$\log_{10}\left(S(\omega)/S_\mathrm{true}(\omega)\right)$ of the predicted power
spectra from the mean power spectrum of the true trajectories; lines show the
mean over all predictions and shaded regions one standard deviation. The gray
band shows the same quantity for the true trajectories themselves, i.e., the
deviation of each true trajectory from the mean of the others, and thus
indicates the natural variability of the true system. The two readouts differ clearly in how well they reproduce the power spectrum. With the rational readout, the
deviation stays within the natural variability over the entire frequency range. The linear readout, in contrast,
deviates by more than the natural variability already at low and intermediate
frequencies, which carry almost all of the signal power. At the highest resolved frequencies ($\omega \gtrsim 50$), where the true spectrum is already several orders of magnitude below its maximum, the linear readout reproduces less than half of the true spectral power.

\subsection{\label{sec:high_dim}Prediction of high-dimensional systems}
A more advanced task is the prediction of high-dimensional chaotic systems.
In this work, we compare both readouts using NGRC on a prototypical example, the
Kuramoto--Sivashinsky (KS) equation~\cite{kuramoto1976persistent, sivashinsky1977nonlinear} observed on $d = 72$ grid points
(see SI), with
training time series of $16{,}000$ steps. For NGRC, this is particularly demanding, since the number of
features, $N = \binom{dm+p}{p} - 1$, grows rapidly with $d$: for the KS system with $d = 72$, even a moderate embedding of $m = 3$ and
polynomial order $p = 2$ yields $N = 23{,}652$ features.

Local approaches, in which each grid point is predicted from its spatial
neighborhood only~\cite{pathak2018model}, avoid this problem and can be extended to
systems without obvious local interactions by generalized local
states~\cite{baur2021predicting}. Besides reducing training cost (time and memory), localization also improves
the forecasts: a global readout with a single ridge parameter cannot
distinguish relevant from irrelevant features and thus also fits spurious
correlations with distant grid points. For spatially homogeneous systems, a
single local model can moreover be shared across all grid points,
multiplying the effective training data~\cite{barbosa2022learning}, which we employ here. Since each local model
predicts a single grid point, our rational readout then also requires only
one linear fit, just like the linear readout (see Sec.~\ref{sec:pade-ngrc} and the SI).

Here, we exploit the periodic boundary conditions and spatial homogeneity of
the KS system and train a single local model shared by all grid points. For grid point $j$, the local state consists of
the values at the $2l+1$ grid points $j-l,\dots,j+l$; the NGRC features are
built from its delay embedding, and the readout predicts the next state at $j$
alone. During the autonomous forecast, all grid points are predicted in
parallel and assembled into the full state, from which the next local states
are formed. Unlike for the low-dimensional systems, where the models learn the increment (Eq.~\eqref{eq:delta-integrator}), for the KS system both readouts are trained to predict the next state directly (Eq.~\eqref{eq:integrator}), since this gave longer forecast horizons in preliminary tests.

The larger system size and the additional neighborhood size $l$ make an
exhaustive grid search over the regularization parameters for every
combination of $m$, $\tau$ and $l$ computationally prohibitive. We therefore
scan the architecture parameters on a grid and determine the regularization
parameters for each combination by Bayesian optimization. Each optimization is
repeated several times with independent initializations to ensure that the
values found lie close to the true optimum. Details of the hyperparameter
optimization, the selected configurations and the statistical evaluation are
given in the SI. The best configurations obtained in this way are then
evaluated on $100$ new, independent pairs of training and test trajectories,
with each autonomous prediction running for $50{,}000$ time steps.

\begin{figure*}[h]
    \centering
    \begin{minipage}[b]{0.53\linewidth}
        \centering
        \includegraphics[width=\linewidth]{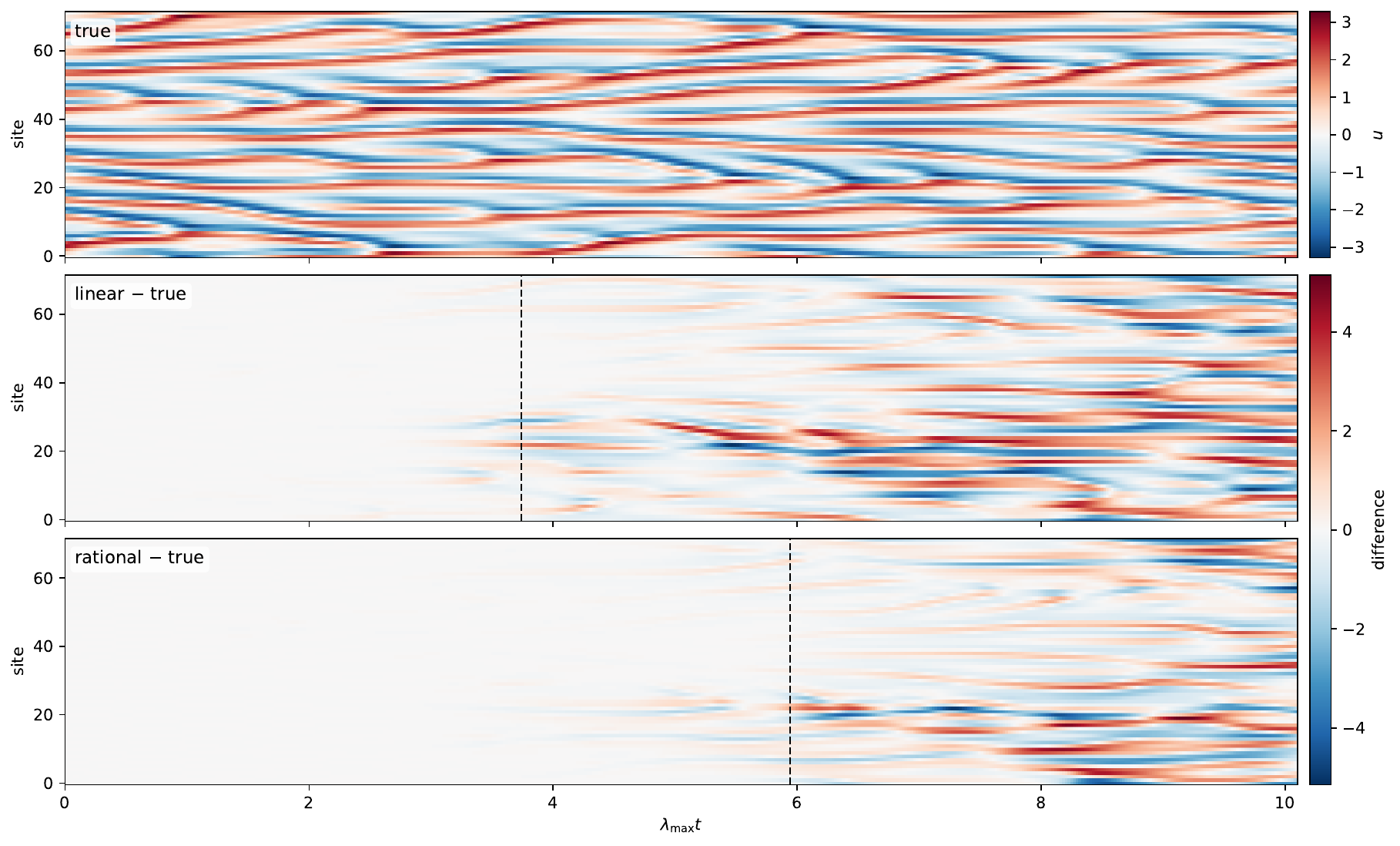}
        \caption{Space-time plot of the true trajectory (top) and of the deviations of
the predictions with linear (middle) and rational readout (bottom) from it,
for a representative test run (closest to the mean in
Fig.~\ref{fig:FH_high_dim}). The dashed lines mark the forecast horizons. The full rollouts are shown in the SI.}
        \label{fig:high_dim_diff}
    \end{minipage}\hfill
    \begin{minipage}[b]{0.44\linewidth}
        \centering
        \includegraphics[width=\linewidth]{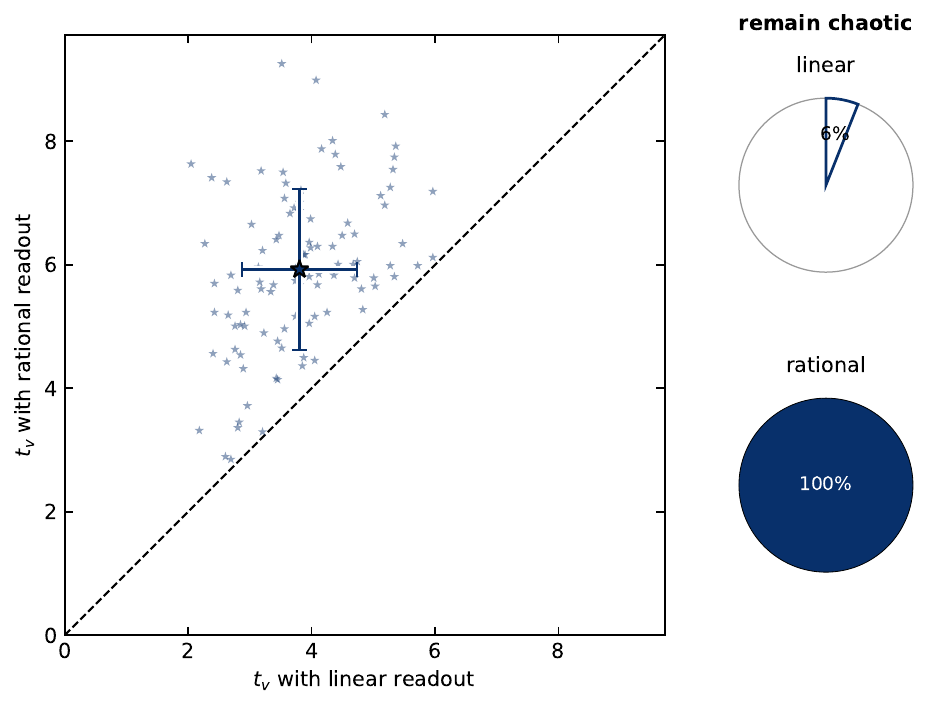}
        \caption{Forecast horizon $t_v$ of the
    rational versus the linear readout for each train and test trajectory combination of the KS system prediction (with mean and standard deviation) and
    the share of trajectories that remain chaotic.}
        \label{fig:FH_high_dim}
    \end{minipage}
\end{figure*}

We find a mean forecast horizon of $3.80 \pm 0.93$ Lyapunov times for the linear
and $5.92 \pm 1.30$ Lyapunov times for the rational readout. The rational readout outperforms the linear one in all $100$
pairs of training and test trajectories (Fig.~\ref{fig:FH_high_dim}). A
representative example of how the two predictions deviate from the true
system over time is shown in Fig.~\ref{fig:high_dim_diff}; the full rollout of
$50{,}000$ steps for this example is given in the SI. Moreover, we again find
that the rational readout is considerably more stable in long-term rollouts:
all $100$ of its predictions remain on the attractor for the full
$50{,}000$ steps, whereas this holds for only $6$ of the $100$ predictions of
the linear readout.

\section{Conclusion and Outlook}
These results demonstrate for three different RC architectures that, for the
models that maximize the mean forecast horizon, the rational readout improves
the short-term prediction accuracy and reproduces the long-term statistical
properties (the climate) of chaotic systems at least as well as, and in
several cases considerably better than, the linear readout. Using NGRC, we
further showed that replacing the linear by the rational readout also yields
more accurate short-term predictions and a better reproduction of the climate
in more challenging forecasting tasks, such as partially observed and
high-dimensional systems. Moreover, a larger fraction of the hyperparameter
configurations reaches long forecast horizons with the rational than with the
linear readout (see the hyperparameter optimization in the SI), indicating
that the rational readout is less sensitive to the choice of the architecture
hyperparameters. Notably, although the models were selected solely for maximal short-term
forecasting accuracy, models with a rational readout remain on the chaotic
attractor in long autonomous rollouts, whereas those with a linear readout
frequently do not in our numerical experiments.

These results show that the increased expressivity of the rational readout is
not only a theoretical property but can translate into a practical advantage.
By introducing essentially one additional hyperparameter (two regularization
parameters instead of one), we gain access to more expressive models that are
still trained by linear regression. We emphasize that we do not introduce a new
architecture, but a generalization of the linear readout commonly used in RC,
which can be combined with any RC architecture. Moreover, the linear readout is
recovered as a limiting case of the rational one (see the SI for the proof): for large
$\beta_\mathrm{den}$, the denominator coefficients are suppressed, and the
rational readout approaches the linear readout with ridge parameter
$\beta_\mathrm{num}$. Hence, an optimization whose range effectively includes
this limit recovers at least the performance of the linear readout on the data
used for model selection, and improves on it whenever the additional
expressivity is beneficial. Our evaluation on new, independent trajectories
confirms that this advantage carries over to unseen data for all systems
considered here.

The exhaustive two-dimensional grid search over the regularization parameters
was performed for a systematic comparison of the two readouts and is not required in
practice. Likewise, the Bayesian optimization for the high-dimensional example
(Sec.~\ref{sec:high_dim} and SI) was deliberately carried out with repeated
independent runs for every hyperparameter combination, to establish that the
advantage of the rational readout is robust and not an artifact of the tuning.
In applications, both regularization parameters can be tuned with far less
effort, so the additional
parameter of the rational readout poses no practical obstacle. Together with the manageable computational overhead of training a rational
readout (see SI), these results make the rational readout a natural
drop-in replacement for the linear readout, and we recommend it as
the default choice in RC in most cases.

There are several straightforward ways in which these results and the presented learning framework might be improved further. As shown in the SI, the linearized fit does not minimize the mean squared
error of the one-step-ahead prediction, but a version in which each sample is weighted by
the squared denominator of the rational readout. Since these weights depend
on the fitted parameters, the fit is biased towards solutions whose denominator is small
in magnitude wherever the prediction error is large. This is a well-known shortcoming of the equation-error linearization of rational least-squares fitting. Despite this bias, the best models with a rational readout outperform those with a linear readout in all
examples considered here. Nevertheless, standard remedies could improve the
results further: iterative reweighting by the denominator of the previous
iteration~\cite{sanathanan1963transfer} counteracts the bias while keeping each
training step a single linear regression, whereas fitting the true output
error directly, e.g., with Levenberg--Marquardt optimization~\cite{levenberg1944method,
marquardt1963algorithm}, abandons the closed-form training. Such remedies might also
help for the hyperparameter configurations in which the linearized fit does not outperform the linear
readout (see SI), for example, where the optimal regularization effectively switches off
the denominator.

\section{Methods}
\label{sec:methods}
\subsection{Reservoir architectures}
In this subsection, we present the RC architectures used to compare the linear
and the rational readout. All architectures map a $d$-dimensional input time
series $\mathbf{X}=(\mathbf{x}_0,\dots,\mathbf{x}_n)$,
$\mathbf{x}_i\in\mathbb{R}^d$, to a sequence of feature vectors
$\mathbf{r}_i$, on which the readout is trained; they differ only in how these
feature vectors are constructed. More details about the
architectures and their hyperparameters (fixed and optimized) can be found in the SI.

\subsubsection{ESN feature vector\label{sec:ESN_feature_vectors}}
ESNs~\cite{jaeger2001echo} generate the feature vectors with the dynamics of a
fixed, randomly connected recurrent neural network. We use a simple variant, in
which the reservoir state at time step $i$ is given by
\begin{equation}
    \mathbf{s}_{i}=\tanh\left(\mathbf{W}_\mathrm{in}\mathbf{x}_{i}
    +\mathbf{A}\mathbf{s}_{i-1}\right),
    \label{eq:esn_update}
\end{equation}
where $\mathbf{W}_\mathrm{in}\in\mathbb{R}^{N/2\times d}$ contains the random
input weights and $\mathbf{A}\in\mathbb{R}^{N/2\times N/2}$ is the sparse random
adjacency matrix of the reservoir, rescaled to a prescribed spectral radius.
Following Lu et al.~\cite{Lu2017}, we do not use the reservoir state directly
but extend it by its element-wise square,
\begin{equation}
    \mathbf{r}_{i}=\big(\mathbf{s}_{i},\,\mathbf{s}_{i}^{2}\big)
    \in\mathbb{R}^{N}.
    \label{eq:esn_feature}
\end{equation}

\subsubsection{NGRC feature vector\label{sec:NGRC_feature_vectors}}
NGRC~\cite{gauthier2021next} replaces the recurrent network by a
deterministic feature construction. A linear time-delay embedding operator
$\mathbf{L}_m^\tau$ collects the current state together with $m-1$ past states
spaced $\tau$ steps apart,
\begin{equation}
    \mathbf{L}_m^\tau(\mathbf{x}_i)=
    \big(\mathbf{x}_i,\mathbf{x}_{i-\tau},\dots,\mathbf{x}_{i-(m-1)\tau}\big)
    \in\mathbb{R}^{dm}.
    \label{eq:delay}
\end{equation}
This embedded vector is lifted into a higher-dimensional feature space by a
polynomial dictionary $\mathbf{P}^{[O]}$, which returns all unique monomials of
the entries of $\mathbf{L}_m^\tau(\mathbf{x}_i)$ with orders in
$O=\{1,\dots,p\}$, giving
\begin{equation}
    \mathbf{r}_{i}=\mathbf{P}^{[O]}\!\big(\mathbf{L}_m^\tau(\mathbf{x}_i)\big).
    \label{eq:feature}
\end{equation}

\subsubsection{Minimal-RC feature vector\label{sec:MIN_feature_vectors}}
Minimal reservoir computing~\cite{ma2023novel} keeps the recurrent structure of an ESN
but removes all randomness and the nonlinear activation function. The
reservoir state is updated linearly,
\begin{equation}
    \mathbf{s}_{i}=\mathbf{W}_\mathrm{in}\mathbf{x}_{i}+\mathbf{A}\mathbf{s}_{i-1},
    \label{eq:minrc_update}
\end{equation}
with fixed block-structured matrices. Each block of $b$ nodes is assigned to
one input feature, i.e., the sum of the coordinates in one nonempty proper
subset $S_j\subset\{1,\dots,d\}$, which gives $n_f=2^d-2$ features and a
reservoir dimension $N=n_f\,b$. The input matrix feeds feature $j$ into block
$j$ with the fixed weights
\begin{equation}
    w_a=\sqrt{1-\frac{a-1}{b-1}},\qquad a=1,\dots,b,
    \label{eq:minrc_weights}
\end{equation}
i.e., $\big(\mathbf{W}_\mathrm{in}\big)_{(j,a),l}=w_a$ if $l\in S_j$ and $0$
otherwise. The reservoir matrix is block diagonal,
\begin{equation}
    \mathbf{A}=\frac{\rho^{*}}{b}\,
    \mathrm{diag}\big(\mathbf{J}_b,\dots,\mathbf{J}_b\big),
    \label{eq:minrc_A}
\end{equation}
where $\mathbf{J}_b$ is the $b\times b$ matrix of ones and $\rho^{*}<1$ is the
spectral radius of $\mathbf{A}$. The nonlinearity is introduced only after
the reservoir: the feature vector is formed by concatenating element-wise
powers of the reservoir state up to order $\eta$,
\begin{equation}
    \mathbf{r}_{i}=\big(\mathbf{s}_{i},\mathbf{s}_{i}^{2},\dots,
    \mathbf{s}_{i}^{\eta}\big)\in\mathbb{R}^{\eta N}.
    \label{eq:minrc_feature}
\end{equation}

\subsection{Performance measures}
We assess the models in two categories: short-term accuracy and long-term
accuracy, i.e., how well the statistical properties of the system are reproduced.

\subsubsection{Short-term accuracy: forecast horizon}
To evaluate the short-term prediction accuracy, we use the forecast horizon,
i.e., the time for which the autonomous prediction $\hat{\mathbf{x}}_i$
stays close to the true continuation $\mathbf{x}_i$ of the test trajectory,
where $i = 1,\dots,n_{\mathrm{pred}}$ counts the forecasted time steps.
Closeness is measured by the normalized error~\cite{pathak2018hybrid}
\begin{equation}
    e_i = \frac{\left\| \mathbf{x}_i - \hat{\mathbf{x}}_i \right\|}
               {\left\langle \left\| \mathbf{x}_i \right\|^{2} \right\rangle^{1/2}},
    \label{eq:normalized_error}
\end{equation}
where $\| \cdot \|$ denotes the Euclidean norm and $\langle \cdot \rangle$
the average over the $n_{\mathrm{pred}}$ steps of the true continuation.
The error is always evaluated on the unscaled data, i.e., in the original
coordinates of the system. With $s_v$ the number of consecutive steps,
starting with the first forecasted state, for which
$e_i < e_{\max} = 0.4$, the forecast horizon in units of Lyapunov times is
\begin{equation}
    t_v = s_v \, \Delta t \, \lambda_{\max},
    \label{eq:forecast_horizon}
\end{equation}
where $\Delta t$ is the sampling time step and $\lambda_{\max}$ the largest
Lyapunov exponent of the system, taken from the literature or computed from
the governing equations (see SI). The subscript $v$ thus refers to the
valid part of the forecast, i.e., the steps and time over which the
prediction stays close to the true continuation. The mean forecast
horizon is also the criterion by which we select the hyperparameters of all
models, i.e., the models are optimized for short-term accuracy.

\subsubsection{\label{sec:long_term}Long-term accuracy}
To assess the long-term stability, each autonomous prediction of
$50{,}000$ steps is first classified as chaotic or non-chaotic. A
prediction is non-chaotic if it diverges, i.e., becomes non-finite or
leaves the region occupied by the true attractor, or if it converges to a
fixed point or a periodic orbit and remains there until the end of the
prediction. The chaotic predictions are then used to assess how well the
trained models reproduce the statistical properties of the systems. For
this purpose, we use a system-dependent subset of the following measures,
which are defined in detail in the SI. The largest Lyapunov exponent
quantifies the average exponential rate at which nearby trajectories in
phase space diverge; we estimate it with the algorithm of Rosenstein et
al.~\cite{rosenstein1993practical}. The correlation dimension
characterizes the geometric complexity of the attractor and is computed
with the Grassberger--Procaccia algorithm~\cite{grassberger1983measuring}.
The power spectrum characterizes the temporal structure of a time series
by the distribution of its variance over frequencies; we estimate it with
Welch's method~\cite{welch1967use}.
\section*{Acknowledgments}
We thank Chris Reinke for valuable discussions and insightful feedback.
This work was supported in part by the
Helmholtz Association and the DLR via the Helmholtz
Young Investigator Group “DataMat.”

\section*{Code and data availability}
The code used to generate the findings of this study is available from the
corresponding author upon reasonable request. The data that support the findings of this study are available from the corresponding author upon reasonable
request.

\section*{Author contributions}
J.S. conceptualized the study, performed the computations, and analyzed the data. J.S., M.A.K., and C.R. interpreted the results, wrote the manuscript, and contributed to its revision. M.A.K. supervised the research and secured funding for the project.

\section*{Competing Interests}
C.R. is co-founder and CSO of Entrox-Systems GmbH, a startup commercializing efficient AI methods. The remaining authors declare no competing interests.

\section*{AI statement}
Large language models assisted in writing and debugging the code for the numerical experiments; all code was tested and validated by the authors. They also assisted in drafting the proof of Proposition S2, and they were used for proof reading and to propose corrections. All suggestions were reviewed by the authors and adopted only after editing and verification. The authors take full responsibility for the content of this article
\bibliographystyle{unsrt}  
\bibliography{references}

@article{maass2002realtime,
  author  = {Maass, Wolfgang and Natschl{\"a}ger, Thomas and Markram, Henry},
  title   = {Real-time computing without stable states: A new framework
             for neural computation based on perturbations},
  journal = {Neural Computation},
  volume  = {14},
  number  = {11},
  pages   = {2531--2560},
  year    = {2002},
  doi     = {10.1162/089976602760407955}
}

@techreport{jaeger2001echo,
  author      = {Jaeger, Herbert},
  title       = {The ``echo state'' approach to analysing and training
                 recurrent neural networks},
  institution = {GMD -- German National Research Center for
                 Information Technology},
  address     = {Sankt Augustin},
  type        = {GMD Report},
  number      = {148},
  year        = {2001},
  doi         = {10.24406/publica-fhg-291111}
}

@article{gauthier2021next,
  author  = {Gauthier, Daniel J. and Bollt, Erik and Griffith, Aaron
             and Barbosa, Wendson A. S.},
  title   = {Next generation reservoir computing},
  journal = {Nature Communications},
  volume  = {12},
  pages   = {5564},
  year    = {2021},
  doi     = {10.1038/s41467-021-25801-2}
}

@article{ma2023novel,
  author  = {Ma, Haochun and Prosperino, Davide and R{\"a}th, Christoph},
  title   = {A novel approach to minimal reservoir computing},
  journal = {Scientific Reports},
  volume  = {13},
  pages   = {12970},
  year    = {2023},
  doi     = {10.1038/s41598-023-39886-w}
}

@incollection{fujii2021quantum,
  author    = {Fujii, Keisuke and Nakajima, Kohei},
  title     = {Quantum reservoir computing: A reservoir approach toward
               quantum machine learning on near-term quantum devices},
  booktitle = {Reservoir Computing: Theory, Physical Implementations,
               and Applications},
  editor    = {Nakajima, Kohei and Fischer, Ingo},
  series    = {Natural Computing Series},
  pages     = {423--450},
  publisher = {Springer},
  address   = {Singapore},
  year      = {2021},
  doi       = {10.1007/978-981-13-1687-6_18}
}

@article{martinezpena2021dynamical,
  author  = {Mart{\'\i}nez-Pe{\~n}a, Rodrigo and Giorgi, Gian Luca
             and Nokkala, Johannes and Soriano, Miguel C.
             and Zambrini, Roberta},
  title   = {Dynamical phase transitions in quantum reservoir computing},
  journal = {Physical Review Letters},
  volume  = {127},
  number  = {10},
  pages   = {100502},
  year    = {2021},
  doi     = {10.1103/PhysRevLett.127.100502}
}

@article{steinegger2025predicting,
  author  = {Steinegger, Joel and R{\"a}th, Christoph},
  title   = {Predicting three-dimensional chaotic systems with four
             qubit quantum systems},
  journal = {Scientific Reports},
  volume  = {15},
  pages   = {6201},
  year    = {2025},
  doi     = {10.1038/s41598-025-87768-0}
}

@article{rosenstein1993practical,
  author  = {Rosenstein, Michael T. and Collins, James J.
             and De Luca, Carlo J.},
  title   = {A practical method for calculating largest {L}yapunov
             exponents from small data sets},
  journal = {Physica D: Nonlinear Phenomena},
  volume  = {65},
  number  = {1--2},
  pages   = {117--134},
  year    = {1993},
  doi     = {10.1016/0167-2789(93)90009-P}
}

@article{welch1967use,
  author  = {Welch, Peter D.},
  title   = {The use of fast {F}ourier transform for the estimation of
             power spectra: A method based on time averaging over short,
             modified periodograms},
  journal = {IEEE Transactions on Audio and Electroacoustics},
  volume  = {15},
  number  = {2},
  pages   = {70--73},
  year    = {1967},
  doi     = {10.1109/TAU.1967.1161901}
}

@article{virtanen2020scipy,
  author  = {Virtanen, Pauli and Gommers, Ralf and Oliphant, Travis E.
             and Haberland, Matt and Reddy, Tyler and Cournapeau, David
             and Burovski, Evgeni and Peterson, Pearu and Weckesser, Warren
             and Bright, Jonathan and others},
  title   = {{SciPy} 1.0: Fundamental algorithms for scientific computing
             in {P}ython},
  journal = {Nature Methods},
  volume  = {17},
  number  = {3},
  pages   = {261--272},
  year    = {2020},
  doi     = {10.1038/s41592-019-0686-2}
}

@article{lorenz1963deterministic,
  author  = {Lorenz, Edward N.},
  title   = {Deterministic nonperiodic flow},
  journal = {Journal of the Atmospheric Sciences},
  volume  = {20},
  number  = {2},
  pages   = {130--141},
  year    = {1963},
  doi     = {10.1175/1520-0469(1963)020<0130:DNF>2.0.CO;2}
}

@article{roessler1976equation,
  author  = {R{\"o}ssler, Otto E.},
  title   = {An equation for continuous chaos},
  journal = {Physics Letters A},
  volume  = {57},
  number  = {5},
  pages   = {397--398},
  year    = {1976},
  doi     = {10.1016/0375-9601(76)90101-8}
}

@book{sprott2003chaos,
  author    = {Sprott, Julien C.},
  title     = {Chaos and Time-Series Analysis},
  publisher = {Oxford University Press},
  address   = {Oxford},
  year      = {2003},
  doi       = {10.1093/oso/9780198508397.001.0001}
}

@article{hoerl1970ridge,
  author  = {Hoerl, Arthur E. and Kennard, Robert W.},
  title   = {Ridge regression: Biased estimation for nonorthogonal problems},
  journal = {Technometrics},
  volume  = {12},
  number  = {1},
  pages   = {55--67},
  year    = {1970},
  doi     = {10.1080/00401706.1970.10488634}
}

@article{tikhonov1963solution,
  author  = {Tikhonov, A. N.},
  title   = {Solution of incorrectly formulated problems and the
             regularization method},
  journal = {Soviet Mathematics Doklady},
  volume  = {4},
  pages   = {1035--1038},
  year    = {1963}
}

@article{pathak2018hybrid,
  author  = {Pathak, Jaideep and Wikner, Alexander and Fussell, Rebeckah
             and Chandra, Sarthak and Hunt, Brian R. and Girvan, Michelle
             and Ott, Edward},
  title   = {Hybrid forecasting of chaotic processes: Using machine learning
             in conjunction with a knowledge-based model},
  journal = {Chaos: An Interdisciplinary Journal of Nonlinear Science},
  volume  = {28},
  number  = {4},
  pages   = {041101},
  year    = {2018},
  doi     = {10.1063/1.5028373}
}

@article{levy1959complex,
  author  = {Levy, E. C.},
  title   = {Complex-curve fitting},
  journal = {IRE Transactions on Automatic Control},
  volume  = {AC-4},
  number  = {1},
  pages   = {37--43},
  year    = {1959},
  month   = may,
  doi     = {10.1109/TAC.1959.6429401}
}

@article{levenberg1944method,
  author  = {Levenberg, Kenneth},
  title   = {A method for the solution of certain non-linear problems in
             least squares},
  journal = {Quarterly of Applied Mathematics},
  volume  = {2},
  number  = {2},
  pages   = {164--168},
  year    = {1944},
  doi     = {10.1090/qam/10666}
}

@article{marquardt1963algorithm,
  author  = {Marquardt, Donald W.},
  title   = {An algorithm for least-squares estimation of nonlinear
             parameters},
  journal = {Journal of the Society for Industrial and Applied Mathematics},
  volume  = {11},
  number  = {2},
  pages   = {431--441},
  year    = {1963},
  doi     = {10.1137/0111030}
}

@article{sanathanan1963transfer,
  author  = {Sanathanan, C. K. and Koerner, J.},
  title   = {Transfer function synthesis as a ratio of two complex
             polynomials},
  journal = {IEEE Transactions on Automatic Control},
  volume  = {8},
  number  = {1},
  pages   = {56--58},
  year    = {1963},
  doi     = {10.1109/TAC.1963.1105517}
}

@article{pathak2018model,
  author  = {Pathak, Jaideep and Hunt, Brian and Girvan, Michelle
             and Lu, Zhixin and Ott, Edward},
  title   = {Model-free prediction of large spatiotemporally chaotic
             systems from data: A reservoir computing approach},
  journal = {Physical Review Letters},
  volume  = {120},
  number  = {2},
  pages   = {024102},
  year    = {2018},
  doi     = {10.1103/PhysRevLett.120.024102}
}

@article{baur2021predicting,
  author  = {Baur, Sebastian and R{\"a}th, Christoph},
  title   = {Predicting high-dimensional heterogeneous time series
             employing generalized local states},
  journal = {Physical Review Research},
  volume  = {3},
  number  = {2},
  pages   = {023215},
  year    = {2021},
  doi     = {10.1103/PhysRevResearch.3.023215}
}

@article{barbosa2022learning,
  author  = {Barbosa, Wendson A. S. and Gauthier, Daniel J.},
  title   = {Learning spatiotemporal chaos using next-generation reservoir
             computing},
  journal = {Chaos: An Interdisciplinary Journal of Nonlinear Science},
  volume  = {32},
  number  = {9},
  pages   = {093137},
  year    = {2022},
  doi     = {10.1063/5.0098707}
}

@article{Lu2017,
  author  = {Lu, Zhixin and Pathak, Jaideep and Hunt, Brian and Girvan, Michelle
             and Brockett, Roger and Ott, Edward},
  title   = {Reservoir observers: Model-free inference of unmeasured variables
             in chaotic systems},
  journal = {Chaos: An Interdisciplinary Journal of Nonlinear Science},
  volume  = {27},
  number  = {4},
  pages   = {041102},
  year    = {2017},
  doi     = {10.1063/1.4979665}
}

@book{baker1996pade,
  author    = {Baker, Jr., George A. and Graves-Morris, Peter},
  title     = {Pad{\'e} Approximants},
  edition   = {2},
  series    = {Encyclopedia of Mathematics and its Applications},
  volume    = {59},
  publisher = {Cambridge University Press},
  address   = {Cambridge},
  year      = {1996},
  doi       = {10.1017/CBO9780511530074}
}

@article{bengio1994learning,
  author  = {Bengio, Yoshua and Simard, Patrice and Frasconi, Paolo},
  title   = {Learning long-term dependencies with gradient descent is difficult},
  journal = {IEEE Transactions on Neural Networks},
  volume  = {5},
  number  = {2},
  pages   = {157--166},
  year    = {1994},
  doi     = {10.1109/72.279181}
}

@inproceedings{pascanu2013difficulty,
  author    = {Pascanu, Razvan and Mikolov, Tomas and Bengio, Yoshua},
  title     = {On the difficulty of training recurrent neural networks},
  booktitle = {Proceedings of the 30th International Conference on Machine
               Learning},
  series    = {Proceedings of Machine Learning Research},
  volume    = {28},
  pages     = {1310--1318},
  publisher = {PMLR},
  year      = {2013}
}

@article{kuramoto1976persistent,
  author  = {Kuramoto, Yoshiki and Tsuzuki, Toshio},
  title   = {Persistent propagation of concentration waves in dissipative
             media far from thermal equilibrium},
  journal = {Progress of Theoretical Physics},
  volume  = {55},
  number  = {2},
  pages   = {356--369},
  year    = {1976},
  doi     = {10.1143/PTP.55.356}
}

@article{grassberger1983measuring,
  author  = {Grassberger, Peter and Procaccia, Itamar},
  title   = {Measuring the strangeness of strange attractors},
  journal = {Physica D: Nonlinear Phenomena},
  volume  = {9},
  number  = {1--2},
  pages   = {189--208},
  year    = {1983},
  doi     = {10.1016/0167-2789(83)90298-1}
}

@article{sivashinsky1977nonlinear,
  author  = {Sivashinsky, G. I.},
  title   = {Nonlinear analysis of hydrodynamic instability in laminar
             flames---{I}. {D}erivation of basic equations},
  journal = {Acta Astronautica},
  volume  = {4},
  number  = {11--12},
  pages   = {1177--1206},
  year    = {1977},
  doi     = {10.1016/0094-5765(77)90096-0}
}

@article{yoo2024efficient,
  author  = {Yoo, Sangmin and Chae, Sieun and Chiang, Tony and Webb, Matthew and Ma, Tao and Paik, Hanjong and Park, Yongmo and Williams, Logan and Nomoto, Kazuki and Xing, Huili G. and Trolier-McKinstry, Susan and Kioupakis, Emmanouil and Heron, John T. and Lu, Wei D.},
  title   = {Efficient data processing using tunable entropy-stabilized oxide memristors},
  journal = {Nature Electronics},
  volume  = {7},
  number  = {6},
  pages   = {466--474},
  year    = {2024},
  doi     = {10.1038/s41928-024-01169-1}
}

@article{yelosarrion2022selfpulsing,
  author  = {Yelo-Sarri{\'o}n, Jes{\'u}s and Leo, Fran{\c{c}}ois
             and Gorza, Simon-Pierre and Parra-Rivas, Pedro},
  title   = {Self-pulsing and chaos in the asymmetrically driven dissipative
             photonic {B}ose--{H}ubbard dimer: A bifurcation analysis},
  journal = {Chaos: An Interdisciplinary Journal of Nonlinear Science},
  volume  = {32},
  number  = {8},
  pages   = {083103},
  year    = {2022},
  doi     = {10.1063/5.0088597}
}

@article{maes2009selfpulsing,
  author  = {Maes, Bjorn and Fiers, Martin and Bienstman, Peter},
  title   = {Self-pulsing and chaos in short chains of coupled nonlinear
             microcavities},
  journal = {Physical Review A},
  volume  = {80},
  number  = {3},
  pages   = {033805},
  year    = {2009},
  doi     = {10.1103/PhysRevA.80.033805}
}

@inproceedings{akiba2019optuna,
  author    = {Akiba, Takuya and Sano, Shotaro and Yanase, Toshihiko
               and Ohta, Takeru and Koyama, Masanori},
  title     = {Optuna: A next-generation hyperparameter optimization
               framework},
  booktitle = {Proceedings of the 25th ACM SIGKDD International Conference
               on Knowledge Discovery \& Data Mining},
  pages     = {2623--2631},
  year      = {2019},
  doi       = {10.1145/3292500.3330701}
}

@inproceedings{snoek2012practical,
  author    = {Snoek, Jasper and Larochelle, Hugo and Adams, Ryan P.},
  title     = {Practical {B}ayesian optimization of machine learning algorithms},
  booktitle = {Advances in Neural Information Processing Systems},
  volume    = {25},
  pages     = {2951--2959},
  year      = {2012}
}

@book{strogatz2024,
  author    = {Strogatz, Steven H.},
  title     = {Nonlinear Dynamics and Chaos: With Applications to Physics,
               Biology, Chemistry, and Engineering},
  edition   = {3},
  publisher = {CRC Press},
  address   = {Boca Raton, FL},
  year      = {2024},
  isbn      = {978-0-367-02650-9},
  doi       = {10.1201/9780429398490}
}

@article{brunton2016,
  author  = {Brunton, Steven L. and Proctor, Joshua L. and Kutz, J. Nathan},
  title   = {Discovering governing equations from data by sparse
             identification of nonlinear dynamical systems},
  journal = {Proceedings of the National Academy of Sciences},
  volume  = {113},
  number  = {15},
  pages   = {3932--3937},
  year    = {2016},
  doi     = {10.1073/pnas.1517384113}
}

@article{farmer1987predicting,
  author  = {Farmer, J. Doyne and Sidorowich, John J.},
  title   = {Predicting Chaotic Time Series},
  journal = {Physical Review Letters},
  volume  = {59},
  number  = {8},
  pages   = {845--848},
  year    = {1987},
  doi     = {10.1103/PhysRevLett.59.845}
}

@article{panahi2025datadriven,
  author  = {Panahi, Shirin and Moradi, Mohammadamin and Bollt, Erik M. and Lai, Ying-Cheng},
  title   = {Data-driven model discovery with {K}olmogorov-{A}rnold networks},
  journal = {Physical Review Research},
  volume  = {7},
  number  = {2},
  pages   = {023037},
  year    = {2025},
  doi     = {10.1103/PhysRevResearch.7.023037}
}

@article{srinivasan2022parallel,
  author  = {Srinivasan, Keshav and Coble, Nolan and Hamlin, Joy and Antonsen, Thomas and Ott, Edward and Girvan, Michelle},
  title   = {Parallel Machine Learning for Forecasting the Dynamics of Complex Networks},
  journal = {Physical Review Letters},
  volume  = {128},
  number  = {16},
  pages   = {164101},
  year    = {2022},
  doi     = {10.1103/PhysRevLett.128.164101}
}

@article{shahi2021longtime,
  author  = {Shahi, Shahrokh and Marcotte, Christopher D. and Herndon, Conner J. and Fenton, Flavio H. and Shiferaw, Yohannes and Cherry, Elizabeth M.},
  title   = {Long-Time Prediction of Arrhythmic Cardiac Action Potentials Using Recurrent Neural Networks and Reservoir Computing},
  journal = {Frontiers in Physiology},
  volume  = {12},
  pages   = {734178},
  year    = {2021},
  doi     = {10.3389/fphys.2021.734178}
}

@article{herteux2024forecasting,
  author  = {Herteux, Joschka and R{\"a}th, Christoph and Martini, Giulia and Baha, Amine and Koupparis, Kyriacos and Lauzana, Ilaria and Piovani, Duccio},
  title   = {Forecasting trends in food security with real time data},
  journal = {Communications Earth \& Environment},
  volume  = {5},
  pages   = {611},
  year    = {2024},
  doi     = {10.1038/s43247-024-01698-9}
}

@article{amann2026nonlinear,
  author  = {Amann, Andreas and L{\"u}dge, Kathy and Parlitz, Ulrich and Small, Michael},
  title   = {Nonlinear dynamics of reservoir computing: Theory, realization, and application},
  journal = {Chaos: An Interdisciplinary Journal of Nonlinear Science},
  volume  = {36},
  number  = {6},
  pages   = {060402},
  year    = {2026},
  doi     = {10.1063/5.0342148}
}

@article{jaeger2004harnessing,
  author  = {Jaeger, Herbert and Haas, Harald},
  title   = {Harnessing Nonlinearity: Predicting Chaotic Systems and Saving Energy in Wireless Communication},
  journal = {Science},
  volume  = {304},
  number  = {5667},
  pages   = {78--80},
  year    = {2004},
  doi     = {10.1126/science.1091277}
}

@article{flynn2021multifunctionality,
  author  = {Flynn, Andrew and Tsachouridis, Vassilios A. and Amann, Andreas},
  title   = {Multifunctionality in a reservoir computer},
  journal = {Chaos: An Interdisciplinary Journal of Nonlinear Science},
  volume  = {31},
  number  = {1},
  pages   = {013125},
  year    = {2021},
  doi     = {10.1063/5.0019974}
}

@article{kong2024reservoir,
  author  = {Kong, Ling-Wei and Brewer, Gene A. and Lai, Ying-Cheng},
  title   = {Reservoir-computing based associative memory and itinerancy for complex dynamical attractors},
  journal = {Nature Communications},
  volume  = {15},
  pages   = {4840},
  year    = {2024},
  doi     = {10.1038/s41467-024-49190-4}
}

@article{herteux2020breaking,
  author  = {Herteux, Joschka and R{\"a}th, Christoph},
  title   = {Breaking symmetries of the reservoir equations in echo state networks},
  journal = {Chaos: An Interdisciplinary Journal of Nonlinear Science},
  volume  = {30},
  number  = {12},
  pages   = {123142},
  year    = {2020},
  doi     = {10.1063/5.0028993}
}

@article{li2024higher,
  author  = {Li, Xin and Zhu, Qunxi and Zhao, Chengli and Duan, Xiaojun and Zhao, Bolin and Zhang, Xue and Ma, Huanfei and Sun, Jie and Lin, Wei},
  title   = {Higher-order {G}ranger reservoir computing: simultaneously achieving scalable complex structures inference and accurate dynamics prediction},
  journal = {Nature Communications},
  volume  = {15},
  pages   = {2506},
  year    = {2024},
  doi     = {10.1038/s41467-024-46852-1}
}

@article{arcomano2020machine,
  author  = {Arcomano, Troy and Szunyogh, Istvan and Pathak, Jaideep and Wikner, Alexander and Hunt, Brian R. and Ott, Edward},
  title   = {A Machine Learning-Based Global Atmospheric Forecast Model},
  journal = {Geophysical Research Letters},
  volume  = {47},
  number  = {9},
  pages   = {e2020GL087776},
  year    = {2020},
  doi     = {10.1029/2020GL087776}
}

@article{pandey2020reservoir,
  author  = {Pandey, Sandeep and Schumacher, J{\"o}rg},
  title   = {Reservoir computing model of two-dimensional turbulent convection},
  journal = {Physical Review Fluids},
  volume  = {5},
  number  = {11},
  pages   = {113506},
  year    = {2020},
  doi     = {10.1103/PhysRevFluids.5.113506}
}

@article{koeglmayr2024extrapolating,
  author  = {K{\"o}glmayr, Daniel and R{\"a}th, Christoph},
  title   = {Extrapolating tipping points and simulating non-stationary dynamics of complex systems using efficient machine learning},
  journal = {Scientific Reports},
  volume  = {14},
  pages   = {507},
  year    = {2024},
  doi     = {10.1038/s41598-023-50726-9}
}

@article{roehm2021model,
  author  = {R{\"o}hm, Andr{\'e} and Gauthier, Daniel J. and Fischer, Ingo},
  title   = {Model-free inference of unseen attractors: Reconstructing phase space features from a single noisy trajectory using reservoir computing},
  journal = {Chaos: An Interdisciplinary Journal of Nonlinear Science},
  volume  = {31},
  number  = {10},
  pages   = {103127},
  year    = {2021},
  doi     = {10.1063/5.0065813}
}

@article{tanaka2019recent,
  author  = {Tanaka, Gouhei and Yamane, Toshiyuki and H{\'e}roux, Jean Benoit and Nakane, Ryosho and Kanazawa, Naoki and Takeda, Seiji and Numata, Hidetoshi and Nakano, Daiju and Hirose, Akira},
  title   = {Recent advances in physical reservoir computing: A review},
  journal = {Neural Networks},
  volume  = {115},
  pages   = {100--123},
  year    = {2019},
  doi     = {10.1016/j.neunet.2019.03.005}
}

@article{vandoorne2014experimental,
  author  = {Vandoorne, Kristof and Mechet, Pauline and Van Vaerenbergh, Thomas and Fiers, Martin and Morthier, Geert and Verstraeten, David and Schrauwen, Benjamin and Dambre, Joni and Bienstman, Peter},
  title   = {Experimental demonstration of reservoir computing on a silicon photonics chip},
  journal = {Nature Communications},
  volume  = {5},
  pages   = {3541},
  year    = {2014},
  doi     = {10.1038/ncomms4541}
}

@article{torrejon2017neuromorphic,
  author  = {Torrejon, Jacob and Riou, Mathieu and Abreu Araujo, Flavio and Tsunegi, Sumito and Khalsa, Guru and Querlioz, Damien and Bortolotti, Paolo and Cros, Vincent and Yakushiji, Kay and Fukushima, Akio and Kubota, Hitoshi and Yuasa, Shinji and Stiles, Mark D. and Grollier, Julie},
  title   = {Neuromorphic computing with nanoscale spintronic oscillators},
  journal = {Nature},
  volume  = {547},
  number  = {7664},
  pages   = {428--431},
  year    = {2017},
  doi     = {10.1038/nature23011}
}

@article{du2017reservoir,
  author  = {Du, Chao and Cai, Fuxi and Zidan, Mohammed A. and Ma, Wen and Lee, Seung Hwan and Lu, Wei D.},
  title   = {Reservoir computing using dynamic memristors for temporal information processing},
  journal = {Nature Communications},
  volume  = {8},
  pages   = {2204},
  year    = {2017},
  doi     = {10.1038/s41467-017-02337-y}
}

@article{moon2019temporal,
  author  = {Moon, John and Ma, Wen and Shin, Jong Hoon and Cai, Fuxi and Du, Chao and Lee, Seung Hwan and Lu, Wei D.},
  title   = {Temporal data classification and forecasting using a memristor-based reservoir computing system},
  journal = {Nature Electronics},
  volume  = {2},
  number  = {10},
  pages   = {480--487},
  year    = {2019},
  doi     = {10.1038/s41928-019-0313-3}
}

@article{milano2022materia,
  author  = {Milano, Gianluca and Pedretti, Giacomo and Montano, Kevin and Ricci, Saverio and Hashemkhani, Shahin and Boarino, Luca and Ielmini, Daniele and Ricciardi, Carlo},
  title   = {In materia reservoir computing with a fully memristive architecture based on self-organizing nanowire networks},
  journal = {Nature Materials},
  volume  = {21},
  number  = {2},
  pages   = {195--202},
  year    = {2022},
  doi     = {10.1038/s41563-021-01099-9}
}

@article{paquot2012optoelectronic,
  author  = {Paquot, Yvan and Duport, Fran{\c{c}}ois and Smerieri, Anteo and Dambre, Joni and Schrauwen, Benjamin and Haelterman, Marc and Massar, Serge},
  title   = {Optoelectronic reservoir computing},
  journal = {Scientific Reports},
  volume  = {2},
  pages   = {287},
  year    = {2012},
  doi     = {10.1038/srep00287}
}

@article{marcucci2020theory,
  author  = {Marcucci, Giulia and Pierangeli, Davide and Conti, Claudio},
  title   = {Theory of Neuromorphic Computing by Waves: Machine Learning by Rogue Waves, Dispersive Shocks, and Solitons},
  journal = {Physical Review Letters},
  volume  = {125},
  number  = {9},
  pages   = {093901},
  year    = {2020},
  doi     = {10.1103/PhysRevLett.125.093901}
}

@article{mccaul2025unwrapping,
  author  = {McCaul, Gerard and Tripathy, Girish and Marcucci, Giulia and Totero Gongora, Juan Sebastian},
  title   = {Unwrapping photonic reservoirs: Enhanced expressivity via random {F}ourier encoding over stretched domains},
  journal = {Chaos: An Interdisciplinary Journal of Nonlinear Science},
  volume  = {35},
  number  = {9},
  pages   = {093129},
  year    = {2025},
  doi     = {10.1063/5.0283442}
}

@article{koester2023datainformed,
  author  = {K{\"o}ster, Felix and Patel, Dhruvit and Wikner, Alexander and Jaurigue, Lina and L{\"u}dge, Kathy},
  title   = {Data-informed reservoir computing for efficient time-series prediction},
  journal = {Chaos: An Interdisciplinary Journal of Nonlinear Science},
  volume  = {33},
  number  = {7},
  pages   = {073109},
  year    = {2023},
  doi     = {10.1063/5.0152311}
}

@article{anderson_more_1972,
  title = {More {{Is Different}}},
  author = {Anderson, P. W.},
  year = 1972,
  journal = {Science},
  volume = {177},
  pages = {393--396},
  publisher = {American Association for the Advancement of Science},
  doi = {10.1126/science.177.4047.393},
  urldate = {2026-01-14}
}

@article{larger2012photonic,
author = {Larger, Laurent and Soriano, Miguel and Brunner, Daniel and Appeltant, L. and Gutiérrez, J. and Pesquera, L. and Mirasso, Claudio and Fischer, Ingo},
year = {2012},
month = {01},
pages = {3241-3249},
title = {Photonic information processing beyond Turing: an optoelectronic implementation of reservoir computing},
volume = {20},
journal = {Optics Express},
doi = {10.1364/OE.20.003241}
}

@ARTICLE{rational_sindy1,
  author={Mangan, Niall M. and Brunton, Steven L. and Proctor, Joshua L. and Kutz, J. Nathan},
  journal={IEEE Transactions on Molecular, Biological, and Multi-Scale Communications}, 
  title={Inferring Biological Networks by Sparse Identification of Nonlinear Dynamics}, 
  year={2016},
  volume={2},
  number={1},
  pages={52-63},
  doi={10.1109/TMBMC.2016.2633265}}

@article{rational_sindy2,
    author = {Kaheman, Kadierdan and Kutz, J. Nathan and Brunton, Steven L.},
    title = {SINDy-PI: a robust algorithm for parallel implicit sparse identification of nonlinear dynamics},
    journal = {Proceedings of the Royal Society A: Mathematical, Physical and Engineering Sciences},
    volume = {476},
    number = {2242},
    pages = {20200279},
    year = {2020},
    month = {10},
    issn = {1364-5021},
    doi = {10.1098/rspa.2020.0279},
    url = {https://doi.org/10.1098/rspa.2020.0279},
    eprint = {https://royalsocietypublishing.org/rspa/article-pdf/doi/10.1098/rspa.2020.0279/638633/rspa.2020.0279.pdf},
}
\end{document}


\maketitle


\tableofcontents
\newpage

\section{Computational cost}
\label{sec:comutational_cost}
The proposed shift in the training paradigm does not depart from what we view
as the main philosophy of RC: training a machine learning model is reduced to a
simple linear regression over a rich function dictionary, namely the reservoir
features. Our learning paradigm still reduces to linear regression in the end,
but it offers strictly greater expressivity and, as shown in the main text,
yields substantially better performance on typical RC benchmark tasks. %

The training cost of standard RC can be written as
$C_{\mathrm{feat}} + C_{\mathrm{lin}}$, where $C_{\mathrm{feat}}$ is the cost of
generating the feature vectors for the training data, which depends on the
architecture, and $C_{\mathrm{lin}}$ is the cost of the linear regression for the linear layer. Since
all output components share one regression matrix, $C_{\mathrm{lin}}$ is
essentially independent of the output dimension. For the rational readout, the
cost becomes $C_{\mathrm{feat}} + a\,d\,C_{\mathrm{lin}}$, where $a$ is a
constant (depending on $N$, i.e. the feature vector dimension) arising from the doubled number of unknowns per regression and $d$ is
the dimension of the target, i.e., the dimension of the dynamical system in
autonomous forecasting. The feature generation is unchanged, and the additional
cost grows only linearly with $d$.

\begin{figure}[h]
	\centering
    \includegraphics[width=\linewidth]{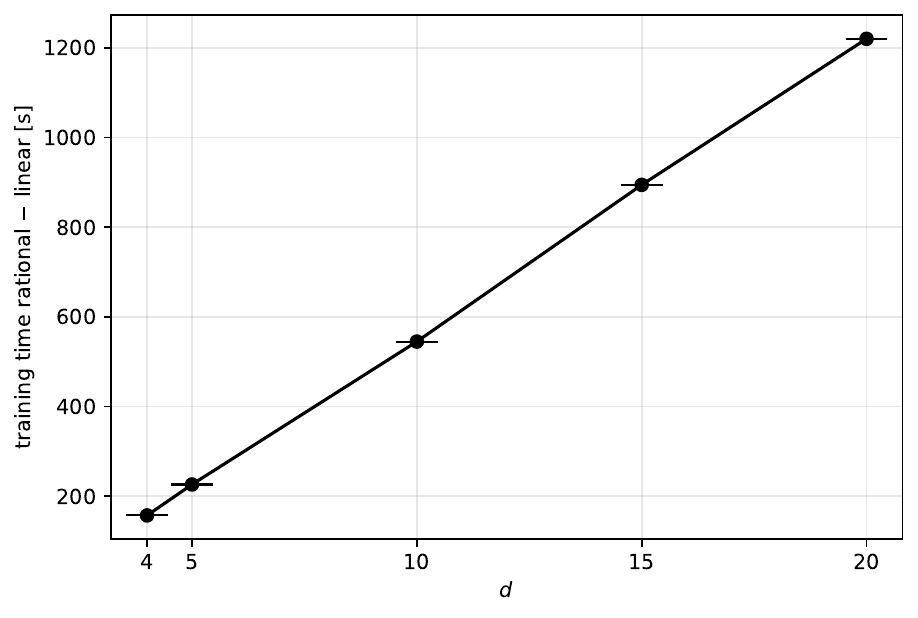}

    \caption{Difference in training time between the ESN with a rational readout and a
    linear readout,
    $\Delta t_{\mathrm{train}} = t_{\mathrm{train}}^{\mathrm{rational}} - t_{\mathrm{train}}^{\mathrm{linear}}$,
    as a function of the system dimension $d$. Both models were
    trained on $5000$ time steps of the same
    trajectories. For this we used a large ESN of $3000$ nodes with the same architecture hyperparameters (not optimized). Points show
    the mean and error bars the standard deviation over $10$ training
    trajectories, with the difference computed per trajectory. All timings were measured on an AMD Ryzen~7~5800H with 16\,GB RAM using a single thread.}
    \label{fig:time_vs_d}
\end{figure}

This means that, at worst, the overhead of our proposed method is only a factor
proportional to $d$, and training remains a fast, closed-form linear
regression. 
In Fig.~\ref{fig:time_vs_d} we show the difference in training
time between the rational and the linear readout as a function of the system
dimension $d$, for an ESN with 3000 nodes (with fixed, non-optimized hyperparameters for all system dimensions $d$ and both readouts). We observe the predicted
linear increase in training time with $d$. We argue that the increased expressivity
will in most cases be worth the additional cost when searching for better
models: although the training time increases, it remains small compared to
other machine learning methods for reasonable system sizes.  Moreover, the $d$ regressions are independent
and can in principle be solved in parallel; we do not exploit this here, so the
timings in Fig.~\ref{fig:time_vs_d} correspond to a straightforward serial implementation. Furthermore, the case shown here represents the worst-case scaling. Many
modern RC approaches to forecasting high-dimensional systems employ local
states~\cite{pathak2018model} or generalized local
states~\cite{baur2021predicting}, in which separate readouts are trained
for individual grid points or small groups of them, so that the linear
readout also requires many independent fits. For spatially homogeneous
systems or systems with symmetries, a single local model can moreover be
shared across all grid points~\cite{barbosa2022learning}, so that both
readouts require only a single fit, as in the
high-dimensional example of the main text.

\section{Recovering the linear readout}
\label{sec:recover_lin_readout}
In the main text we stated that the rational readout is strictly more
expressive than the linear readout: for $\mathbf c_j=\mathbf 0$ it reduces
exactly to a linear readout, whereas for $\mathbf c_j\neq\mathbf 0$ it is in
general not a linear function of the features. This is why we regard our
newly proposed learning paradigm of RC as a generalization of the standard
one.

As we show below, the training of the rational readout described in the
main text recovers the solution of the standard linear readout,
trained by ridge regression with regularization strength
$\beta_\mathrm{num}$, in the limit $\beta_\mathrm{den}\to\infty$.
The Proposition below bounds the deviation from the
linear readout for every $\beta_\mathrm{den}$; the constants of these bounds are
given explicitly in Eq.~\eqref{eq:si-constants} of the proof. The recovery of
the linear readout is also visible in practice in
Figs.~\ref{fig:lorenz_heatmap_esn}--\ref{fig:windmi_heatmap_ngrc} and
Fig.~\ref{fig:kerr_heatmap} for the ESN and NGRC: for every
hyperparameter configuration, the rational readout performs at least as well
as the linear readout (up to deviations of $0.01$ Lyapunov times in a few
cells of Fig.~\ref{fig:kerr_heatmap}), since in the worst case the grid
search over the regularization strengths selects a $\beta_\mathrm{den}$ that
is large enough to recover the linear solution, with the denominator weights
effectively switched off. For some configurations of the
minimal RC the rational readout remains below the linear one; presumably,
recovering the linear readout would require larger regularization strengths
$\beta_\mathrm{den}$ than those covered by our grid. Nevertheless, the
best overall configuration of the minimal RC is also obtained with the
rational readout for the experiments presented in this paper.

For convenience, we recall the two solutions from the main text. Let
$\bar{\mathbf R}\in\mathbb R^{(N+1)\times T}$ be the feature matrix whose columns
are the feature vectors $\bar{\mathbf r}_i=(1,\mathbf r_i)$ of the $T$ training
samples, and let $\mathbf Y\in\mathbb R^{d\times T}$ be the matrix of the
targets. The linear readout with regularization strength $\beta$ is
\begin{equation}
    \mathbf W_\mathrm{out}=\mathbf Y\bar{\mathbf R}^{\mathsf T}
    \big(\bar{\mathbf R}\bar{\mathbf R}^{\mathsf T}+\beta\,\mathbf I_{N+1}\big)^{-1},
    \label{eq:si-wout}
\end{equation}
and the weights $\boldsymbol\theta_j=(\mathbf a_j;\mathbf c_j)$ of the rational
readout for the output dimension $j$ are
\begin{equation}
    \boldsymbol\theta_j^{\mathsf T}=
    \mathbf y_j\mathbf M_j^{\mathsf T}
    \big(\mathbf M_j\mathbf M_j^{\mathsf T}+\boldsymbol\Gamma_j\big)^{-1},
    \qquad
    \boldsymbol\Gamma_j=
    \begin{pmatrix}\beta_{j,\mathrm{num}}\mathbf I_{N+1} & \mathbf 0\\[2pt]
                    \mathbf 0 & \beta_{j,\mathrm{den}}\mathbf I_{N}\end{pmatrix},
    \label{eq:si-solve}
\end{equation}
where $\mathbf y_j$ is the $j$-th row of $\mathbf Y$ and the augmented feature
matrix $\mathbf M_j\in\mathbb R^{(2N+1)\times T}$ has the columns
$\mathbf m_{j,i}=(\bar{\mathbf r}_i;\,-y_{j,i}\,\mathbf r_i)$
(Eqs.~\eqref{eq:ngrc-wout} and \eqref{eq:pade-solve} of the main text).

\begin{proposition*}
Let $\beta_\mathrm{num}>0$ and, for an output dimension $j$, let
$\boldsymbol\theta_j=(\mathbf a_j;\mathbf c_j)$ be the solution~\eqref{eq:si-solve} with
$\beta_{j,\mathrm{num}}=\beta_\mathrm{num}$ and
$\beta_{j,\mathrm{den}}=\beta_\mathrm{den}$. Let $\mathbf w_j^{\mathsf T}$ be
the $j$-th row of the linear solution $\mathbf W_\mathrm{out}$ of
Eq.~\eqref{eq:si-wout} with $\beta=\beta_\mathrm{num}$. Then there are
constants $\alpha_j$ and $\gamma_j$, independent of $\beta_\mathrm{den}$, such
that for all $\beta_\mathrm{den}>0$
\begin{equation}
    \lVert\mathbf a_j-\mathbf w_j\rVert\le\frac{\alpha_j}{\beta_\mathrm{den}},
    \qquad
    \lVert\mathbf c_j\rVert\le\frac{\gamma_j}{\beta_\mathrm{den}} .
    \label{eq:si-bounds}
\end{equation}
Consequently, for $\beta_\mathrm{den}\to\infty$ the rational readout
converges to the linear readout, uniformly on bounded sets of feature
vectors.
\end{proposition*}

\begin{proof}
We fix $j$ and drop the index. Throughout, $\lVert\cdot\rVert$ denotes the
Euclidean norm of a vector and $\lVert\cdot\rVert_2$ the spectral norm of a
matrix. Let
$\mathbf R\in\mathbb R^{N\times T}$ be the matrix with columns
$\mathbf r_i$, that is, $\bar{\mathbf R}$ without its bias row, let
$\mathbf D=\operatorname{diag}(\mathbf y)$, and let
$\mathbf Z=\mathbf R\mathbf D$, whose columns are $y_i\mathbf r_i$. The
augmented feature matrix $\mathbf M$ of Eq.~\eqref{eq:si-solve} then has the
upper block $\bar{\mathbf R}$ and the lower block $-\mathbf Z$.

\textit{Normal equations.}
Since $\boldsymbol\Gamma$ is positive definite, so is
$\mathbf M\mathbf M^{\mathsf T}+\boldsymbol\Gamma$, and transposing
Eq.~\eqref{eq:si-solve} shows that $\boldsymbol\theta$ is the unique
solution of
$(\mathbf M\mathbf M^{\mathsf T}+\boldsymbol\Gamma)\boldsymbol\theta
=\mathbf M\mathbf y^{\mathsf T}$. In block form,
\begin{equation}
    \begin{pmatrix}\mathbf A & \mathbf B\\ \mathbf B^{\mathsf T} & \mathbf C\end{pmatrix}
    \begin{pmatrix}\mathbf a\\ \mathbf c\end{pmatrix}
    =\begin{pmatrix}\mathbf g\\ \mathbf h\end{pmatrix},
    \label{eq:si-block}
\end{equation}
with
\begin{equation}
\begin{aligned}
    \mathbf A&=\bar{\mathbf R}\bar{\mathbf R}^{\mathsf T}+\beta_\mathrm{num}\mathbf I_{N+1}, &
    \mathbf B&=-\bar{\mathbf R}\mathbf Z^{\mathsf T}, &
    \mathbf C&=\mathbf Z\mathbf Z^{\mathsf T}+\beta_\mathrm{den}\mathbf I_{N},\\
    \mathbf g&=\bar{\mathbf R}\mathbf y^{\mathsf T}, &
    \mathbf h&=-\mathbf Z\mathbf y^{\mathsf T}. & &
\end{aligned}
    \label{eq:si-defs}
\end{equation}
For $\mathbf c=\mathbf 0$, the first block row is the normal equation of the linear ridge problem: transposing the
$j$-th row of Eq.~\eqref{eq:si-wout} with $\beta=\beta_\mathrm{num}$ and using
the symmetry of $\mathbf A$ gives
\begin{equation}
    \mathbf w=\mathbf A^{-1}\mathbf g .
    \label{eq:si-w}
\end{equation}
Note that $\mathbf A$ and $\mathbf g$ do not depend on $\beta_\mathrm{den}$;
only $\mathbf C$ does. In particular, neither $\mathbf w$ nor the training
residual
$\boldsymbol\varepsilon=\mathbf y^{\mathsf T}-\bar{\mathbf R}^{\mathsf T}\mathbf w$
of the linear readout depends on $\beta_\mathrm{den}$.

\textit{Elimination of $\mathbf c$.}
Since $\mathbf Z\mathbf Z^{\mathsf T}$ is positive semidefinite,
$\mathbf C\succeq\beta_\mathrm{den}\mathbf I_N$ is invertible, and the second
block row of Eq.~\eqref{eq:si-block} gives
\begin{equation}
    \mathbf c=\mathbf C^{-1}\big(\mathbf h-\mathbf B^{\mathsf T}\mathbf a\big).
    \label{eq:si-c-elim}
\end{equation}
Inserting this into the first block row yields
$\mathbf S\,\mathbf a=\mathbf g-\mathbf B\mathbf C^{-1}\mathbf h$ with the Schur
complement $\mathbf S=\mathbf A-\mathbf B\mathbf C^{-1}\mathbf B^{\mathsf T}$,
which is positive definite as a Schur complement of a positive definite matrix.
Using $\mathbf g=\mathbf A\mathbf w$ from Eq.~\eqref{eq:si-w},
\begin{equation}
    \mathbf S(\mathbf a-\mathbf w)
    =\mathbf g-\mathbf B\mathbf C^{-1}\mathbf h
     -\big(\mathbf A-\mathbf B\mathbf C^{-1}\mathbf B^{\mathsf T}\big)\mathbf w
    =-\mathbf B\mathbf C^{-1}\big(\mathbf h-\mathbf B^{\mathsf T}\mathbf w\big).
    \label{eq:si-a-minus-w}
\end{equation}

\textit{Weighted ridge form.}
Let
$\boldsymbol\Omega=\mathbf I_T-\mathbf Z^{\mathsf T}\mathbf C^{-1}\mathbf Z$.
Inserting $\mathbf B$, $\mathbf g$, and $\mathbf h$ from
Eq.~\eqref{eq:si-defs}, the Schur complement and the equation
$\mathbf S\,\mathbf a=\mathbf g-\mathbf B\mathbf C^{-1}\mathbf h$ become
\begin{equation}
    \mathbf S=\bar{\mathbf R}\boldsymbol\Omega\bar{\mathbf R}^{\mathsf T}
    +\beta_\mathrm{num}\mathbf I_{N+1},
    \qquad
    \mathbf S\,\mathbf a=\bar{\mathbf R}\boldsymbol\Omega\,\mathbf y^{\mathsf T}.
    \label{eq:si-weighted}
\end{equation}
The numerator weights thus solve the ridge regression of the linear readout,
but with the weight matrix $\boldsymbol\Omega$; the linear
readout~\eqref{eq:si-w} is the case $\boldsymbol\Omega=\mathbf I_T$.

\textit{Bound on $\boldsymbol\Omega$.}
Let $\kappa=\lVert\mathbf Z\rVert_2^2$ and
$q=\beta_\mathrm{den}/(\beta_\mathrm{den}+\kappa)$. Inserting a singular value
decomposition of $\mathbf Z$ shows that the eigenvalues of the symmetric matrix
$\mathbf Z^{\mathsf T}\mathbf C^{-1}\mathbf Z$ are
$\sigma^2/(\sigma^2+\beta_\mathrm{den})$, where $\sigma$ runs through the
singular values of $\mathbf Z$, together with zero if $\mathbf Z$ has a
nontrivial kernel. These values increase with $\sigma^2$, and the largest
$\sigma^2$ is $\kappa$, so they lie between $0$ and
$\kappa/(\kappa+\beta_\mathrm{den})=1-q$. Hence
\begin{equation}
    \mathbf 0\preceq\mathbf Z^{\mathsf T}\mathbf C^{-1}\mathbf Z\preceq(1-q)\,\mathbf I_T,
    \qquad\text{that is,}\qquad
    q\,\mathbf I_T\preceq\boldsymbol\Omega\preceq\mathbf I_T .
    \label{eq:si-omega}
\end{equation}

\textit{Bound on $\mathbf S^{-1}$.}
Let $\mu\ge\beta_\mathrm{num}$ be the smallest eigenvalue of $\mathbf A$. By
Eqs.~\eqref{eq:si-weighted} and \eqref{eq:si-omega} and by $q\le 1$,
$\mathbf S\succeq q\,\bar{\mathbf R}\bar{\mathbf R}^{\mathsf T}+\beta_\mathrm{num}\mathbf I_{N+1}
\succeq q\,\mathbf A\succeq q\mu\,\mathbf I_{N+1}$,
and thus $\lVert\mathbf S^{-1}\rVert_2\le 1/(q\mu)$ for every
$\beta_\mathrm{den}>0$.

\textit{Convergence of $\mathbf a$ and $\mathbf c$.}
Since
$\mathbf h-\mathbf B^{\mathsf T}\mathbf w=-\mathbf Z\boldsymbol\varepsilon$,
the right-hand side of Eq.~\eqref{eq:si-a-minus-w} equals
$-\bar{\mathbf R}\,\mathbf Z^{\mathsf T}\mathbf C^{-1}\mathbf Z\,\boldsymbol\varepsilon$,
and the bound on $\mathbf S^{-1}$ together with Eq.~\eqref{eq:si-omega} gives
\[
    \lVert\mathbf a-\mathbf w\rVert
    \le\frac{1-q}{q\mu}\,\lVert\bar{\mathbf R}\rVert_2\,\lVert\boldsymbol\varepsilon\rVert
    =\frac{\kappa}{\beta_\mathrm{den}}\,
     \frac{\lVert\bar{\mathbf R}\rVert_2\,\lVert\boldsymbol\varepsilon\rVert}{\mu}.
\]
For $\mathbf c$, let
$\mathbf e=\bar{\mathbf R}^{\mathsf T}\mathbf a-\mathbf Z^{\mathsf T}\mathbf c-\mathbf y^{\mathsf T}$
be the vector of the residuals $e_i$ of Sec.~\ref{sec:loss_function}. Written
out, the second block row of Eq.~\eqref{eq:si-block} is
$-\mathbf Z\bar{\mathbf R}^{\mathsf T}\mathbf a
+\mathbf Z\mathbf Z^{\mathsf T}\mathbf c+\beta_\mathrm{den}\mathbf c
=-\mathbf Z\mathbf y^{\mathsf T}$,
that is, $\beta_\mathrm{den}\,\mathbf c=\mathbf Z\mathbf e$. Moreover,
$\boldsymbol\theta$ minimizes the loss $\mathcal L_\mathrm{lin}$ of
Eq.~\eqref{eq:linearized_loss}, whose stationarity condition is the normal
equation above, so that
$\lVert\mathbf e\rVert^2\le\mathcal L_\mathrm{lin}(\mathbf a,\mathbf c)
\le\mathcal L_\mathrm{lin}(\mathbf 0,\mathbf 0)=\lVert\mathbf y\rVert^2$.
With $\lVert\mathbf Z\rVert_2=\sqrt\kappa$ we obtain
$\lVert\mathbf c\rVert\le\sqrt\kappa\,\lVert\mathbf y\rVert/\beta_\mathrm{den}$.
Restoring the index $j$, the bounds~\eqref{eq:si-bounds} hold with
\begin{equation}
    \alpha_j=\frac{\kappa_j\,\lVert\bar{\mathbf R}\rVert_2\,\lVert\boldsymbol\varepsilon_j\rVert}{\mu},
    \qquad
    \gamma_j=\sqrt{\kappa_j}\,\lVert\mathbf y_j\rVert,
    \qquad
    \kappa_j=\lVert\mathbf R\mathbf D_j\rVert_2^2 .
    \label{eq:si-constants}
\end{equation}

\textit{Convergence of the readout.}
We again drop the index $j$. Let $\bar{\mathbf r}=(1,\mathbf r)$ with $\lVert\bar{\mathbf r}\rVert\le K$,
and let $\beta_\mathrm{den}\ge 2K\gamma$. Then
$|\mathbf c^{\mathsf T}\mathbf r|\le K\lVert\mathbf c\rVert\le 1/2$, so the
denominator of the rational readout is at least $1/2$, and
Eq.~\eqref{eq:pade-readout} of the main text gives
\begin{equation}
    \big|\hat f(\bar{\mathbf r})-\mathbf w^{\mathsf T}\bar{\mathbf r}\big|
    =\frac{\big|(\mathbf a-\mathbf w)^{\mathsf T}\bar{\mathbf r}
           -(\mathbf w^{\mathsf T}\bar{\mathbf r})(\mathbf c^{\mathsf T}\mathbf r)\big|}
          {1+\mathbf c^{\mathsf T}\mathbf r}
    \le\frac{2K\big(\alpha+K\lVert\mathbf w\rVert\,\gamma\big)}{\beta_\mathrm{den}},
\end{equation}
which tends to zero uniformly in $\bar{\mathbf r}$. Since this holds for
every $j$ with the same $\beta_\mathrm{num}$, the rational readout converges
to the linear readout of Eq.~\eqref{eq:si-wout} with
$\beta=\beta_\mathrm{num}$.

\end{proof}

\section{Supplementary methods}
\label{sec:supp_m}

\subsection{More about Long-term measures}
In the following, we define in detail the measures used to compare how well the
models reproduce the statistical properties of the systems. We first comment on
the estimation of the largest Lyapunov exponent $\lambda_{\max}$ and the
correlation dimension $\nu$. Both quantities are estimated from finite time
series, and such estimates are subject to systematic biases. The estimated values can therefore deviate from the exact values
of the underlying equations. For our purpose, however, exact values are not required. We do not use the
estimators to determine the exact invariants of the systems, but as statistics
of the time series: we test whether the predicted trajectories yield the same
values as the true ones. Since both are analyzed with the same algorithms,
identical parameters, and trajectories of the same length, a systematic bias
with respect to the exact values does not affect this comparison. For the climate comparison, the ground-truth values of the largest
Lyapunov exponent and the correlation dimension are not taken from the
literature but estimated with the same methods from numerically integrated
trajectories of the true systems, using the same number and length of
trajectories as for the predictions. This differs from the value of
$\lambda_{\max}$ used to express the forecast horizon in Lyapunov times, which is taken from the literature or
computed directly from the governing equations.

\paragraph{Largest Lyapunov exponent}
The temporal complexity of a system is characterized by its Lyapunov exponents, which quantify the average exponential growth rate of small perturbations in the different directions of phase space. A system is chaotic if at least one Lyapunov exponent is positive, and its magnitude sets the timescale on which the system becomes unpredictable. The largest Lyapunov exponent $\lambda_{\max}$ describes the fastest divergence of initially nearby trajectories,
\begin{equation}
    d(t) = c \cdot e^{\lambda_{\max} t},
    \label{eq:lyapunov_divergence}
\end{equation}
where $d(t)$ is their distance. $\lambda_{\max}$ dominates the long-term divergence and can be estimated efficiently from data with the Rosenstein algorithm \cite{rosenstein1993practical}, making it a well-suited characteristic measure for chaotic systems.

\paragraph{Correlation dimension}
The correlation dimension quantifies the structural complexity of an attractor, i.e., the dimensionality of the region of phase space populated by the trajectory. It is based on the correlation integral
\begin{equation}
    C(r) = \lim_{M \to \infty} \frac{1}{M^2} \sum_{i,j=1}^{M} \Theta\left(r - \left\| \mathbf{x}_i - \mathbf{x}_j \right\|\right),
    \label{eq:correlation_integral}
\end{equation}
where $\Theta$ is the Heaviside function, so that $C(r)$ is the probability that two states on the trajectory are closer than $r$. For a self-similar strange attractor, $C(r) \propto r^{\nu}$ within a certain range of $r$, and the scaling exponent $\nu$ is the correlation dimension. We estimate $\nu$ from data with the Grassberger--Procaccia algorithm \cite{grassberger1983measuring}.

\paragraph{Power spectrum}
The power spectrum characterizes the temporal structure of a time series by
the distribution of its variance over frequencies. For a scalar time series
$x(t)$ observed over a time window of length $T'$, it is defined as
\begin{equation}
    S(\omega) = \lim_{T' \to \infty} \frac{1}{T'} \left\langle \left|
    \int_{0}^{T'} x(t)\, e^{-i\omega t}\, dt \right|^{2} \right\rangle,
    \label{eq:power_spectrum}
\end{equation}
where $\omega$ is the angular frequency and $\langle \cdot \rangle$ denotes
the ensemble average. We estimate $S(\omega)$ for each observed variable
from data with Welch's method~\cite{welch1967use}.

\subsection{RC architectures and hyperparameters}
\begin{figure}[h!]
	\centering
    \includegraphics[width=\linewidth]{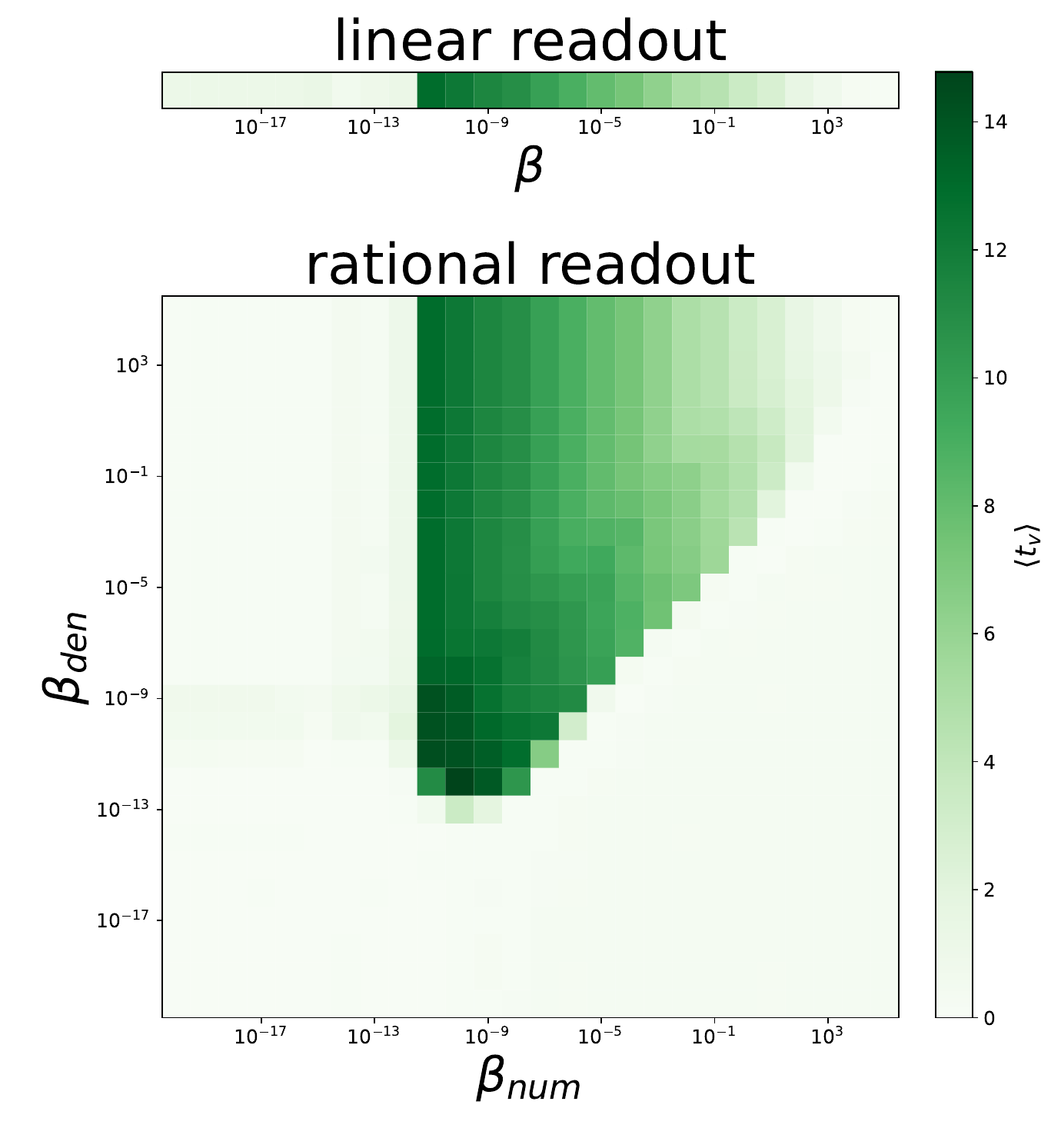}
    \caption{Mean forecast horizon on the Lorenz system as a function of the
regularization parameters, for the linear (top) and the rational (bottom) readout. The
reservoir is an ESN with mean degree $\langle k\rangle = 8$ and spectral
radius $\rho = 0.6$. Each value is averaged over 100 independent
combinations of training and test trajectories.}
    \label{fig:Lorenz_regularization_heatmap}
\end{figure}

\begin{figure}[h!]
	\centering
    \includegraphics[width=\linewidth]{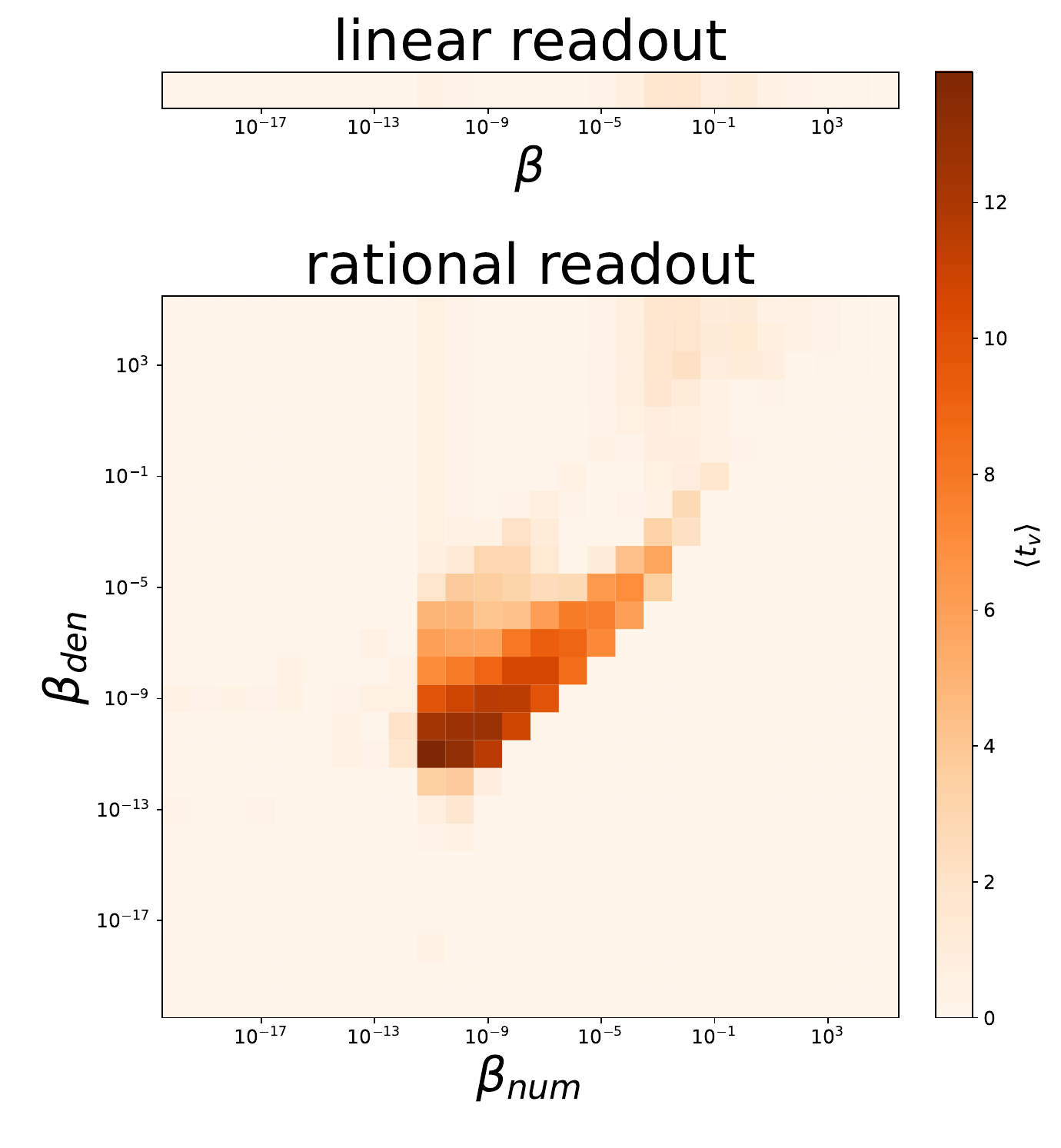}
    \caption{Mean forecast horizon on the Rössler system as a function of the
regularization parameters, for the linear (top) and the rational (bottom) readout. The
reservoir is an ESN with mean degree $\langle k\rangle = 8$ and spectral
radius $\rho = 0.1$. Each value is averaged over 100 independent
combinations of training and test trajectories.}
    \label{fig:roessler_regularization_heatmap}
\end{figure}

In this work, we compare linear and rational readouts for three RC
architectures: ESNs, NGRC and minimal RC. Their feature vectors are defined in Sec.~\ref{sec:methods} of the main text. In the following, we describe the
hyperparameters of each architecture and specify the search spaces and fixed
parameters used in the numerical experiments. For all architectures, the
regularization parameter $\beta$ of the linear readout is optimized over logarithmically spaced values in $[10^{-20},10^{5}]$. For the rational
readout, the two regularization parameters $\beta_\mathrm{num}$ and
$\beta_\mathrm{den}$ are optimized over all combinations of the same
values. For the low-dimensional systems, this optimization is performed as a grid search over the regularization parameters; examples for different dynamical systems are shown in Figs.~\ref{fig:Lorenz_regularization_heatmap} and \ref{fig:roessler_regularization_heatmap}. For the high-dimensional system, in contrast, a full grid search is computationally prohibitive, and we instead use Bayesian optimization over the regularization parameters, as detailed in Sec.~\ref{sec:baysian_high_dim}. All data sets are standardized to zero mean and unit standard deviation per variable, using the mean and standard deviation of the training data. The same transformation is applied to the test data before prediction, and forecasts are transformed back afterwards. For both the ESN and the minimal RC architecture, a warm-up and synchronization length of 500 consecutive steps is used. For the low-dimensional examples, the best-performing hyperparameters found during the search are listed in Table~\ref{tab:hyperparameters}.

\begin{figure}[h!]
	\centering
    \includegraphics[width=\linewidth]{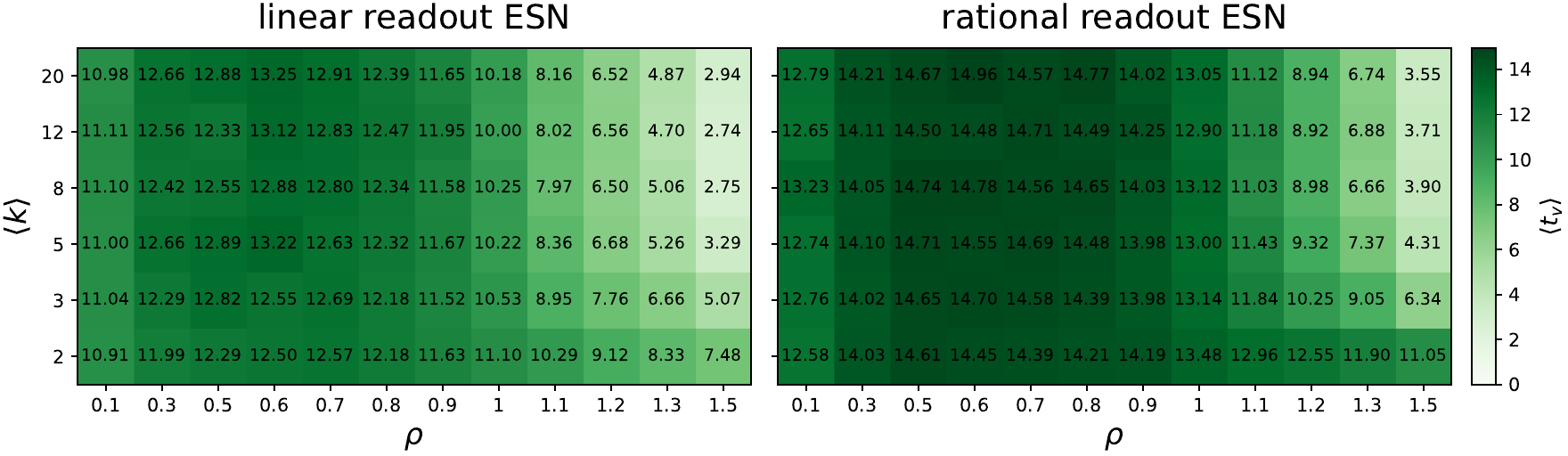}
    \caption{Hyperparameter optimization of an ESN forecasting the Lorenz
system. The heatmaps show the mean forecast horizon $\langle t_v \rangle$
(in Lyapunov times) for each combination of mean degree $\langle k \rangle$
and spectral radius $\rho$, with a linear readout (left) and a rational
readout (right). Each cell gives the best value found in a grid search
over the regularization parameters ($\beta$ for the linear readout,
$\beta_{\mathrm{num}}$ and $\beta_{\mathrm{den}}$ for the rational
readout), averaged over 100 independent combinations of training and test
trajectories.}
    \label{fig:lorenz_heatmap_esn}
\end{figure}

\begin{figure}[h!]
	\centering
    \includegraphics[width=\linewidth]{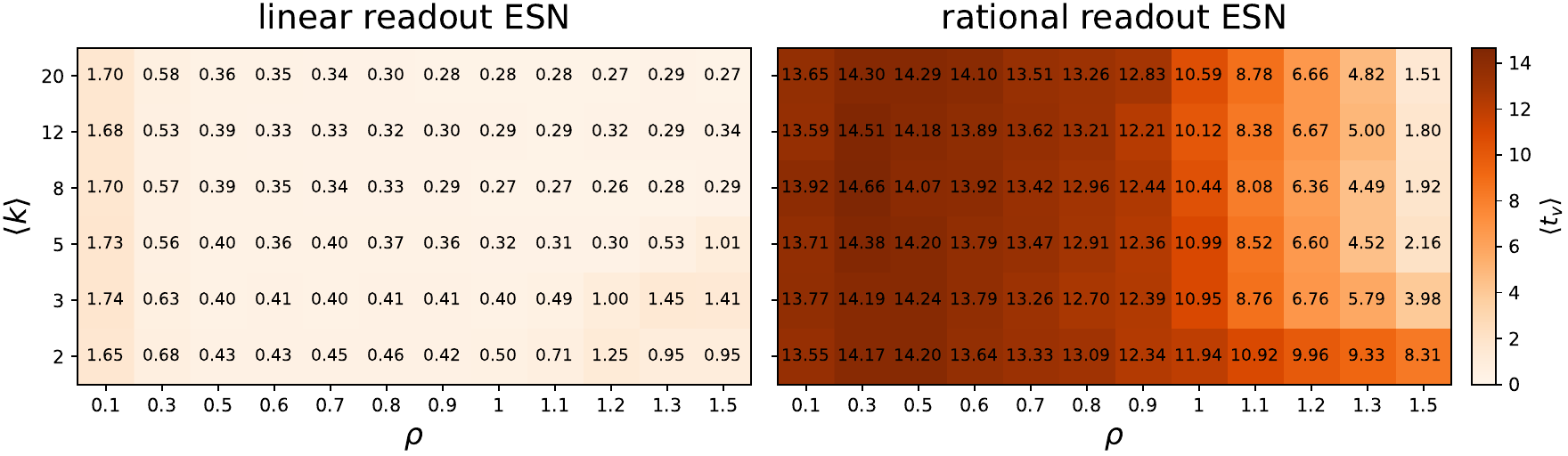}
    \caption{Hyperparameter optimization of an ESN forecasting the R\"ossler
system. The heatmaps show the mean forecast horizon $\langle t_v \rangle$
(in Lyapunov times) for each combination of mean degree $\langle k \rangle$
and spectral radius $\rho$, with a linear readout (left) and a rational
readout (right). Each cell gives the best value found in a grid search
over the regularization parameters ($\beta$ for the linear readout,
$\beta_{\mathrm{num}}$ and $\beta_{\mathrm{den}}$ for the rational
readout), averaged over 100 independent combinations of training and test
trajectories.}
    \label{fig:roessler_heatmap_esn}
\end{figure}

\begin{figure}[h!]
	\centering
    \includegraphics[width=\linewidth]{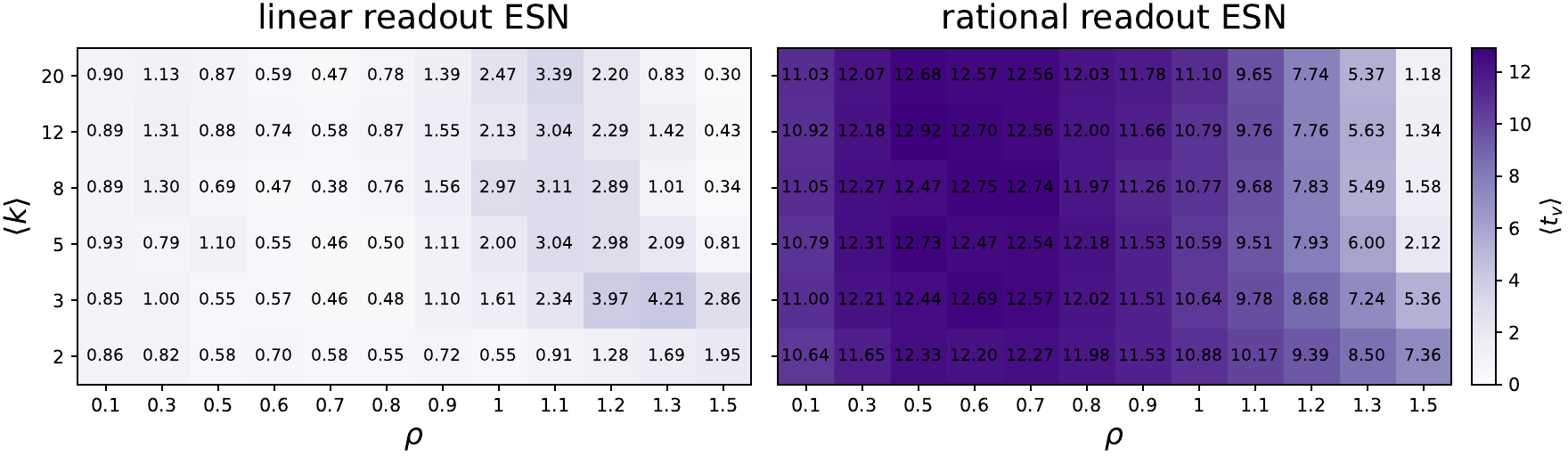}
    \caption{Hyperparameter optimization of an ESN forecasting the WINDMI
system. The heatmaps show the mean forecast horizon $\langle t_v \rangle$
(in Lyapunov times) for each combination of mean degree $\langle k \rangle$
and spectral radius $\rho$, with a linear readout (left) and a rational
readout (right). Each cell gives the best value found in a grid search
over the regularization parameters ($\beta$ for the linear readout,
$\beta_{\mathrm{num}}$ and $\beta_{\mathrm{den}}$ for the rational
readout), averaged over 100 independent combinations of training and test
trajectories.}
    \label{fig:windmi_heatmap_esn}
\end{figure}

\paragraph{ESN}
Echo state networks are characterized by the dimension $N/2$ of the internal
reservoir state $\mathbf{s}_i$. The reservoir adjacency matrix $\mathbf{A}$ is constructed as a random
Erdős--Rényi network: each off-diagonal element is nonzero independently with
probability $\langle k\rangle/(N/2-1)$, so that every node has on average
$\langle k\rangle$ outgoing (and incoming) connections; self-connections are
excluded. The nonzero elements are drawn uniformly from $[-0.5,0.5)$, and the
matrix is subsequently rescaled such that its spectral radius, i.e., the
largest absolute value of its eigenvalues, equals a prescribed value $\rho$.
The input matrix $\mathbf{W}_\mathrm{in}$ is sparse: each reservoir node
receives exactly one input coordinate, chosen uniformly at random, with a
weight drawn uniformly from $[-\sigma_\mathrm{in},\sigma_\mathrm{in}]$, where
we fix $\sigma_\mathrm{in}=1$. Both matrices are generated once from fixed
random seeds and are not modified during training. The ESN is thus determined
by the reservoir size $N/2$ (which is fixed at $N/2=500$ for this work), the average degree $\langle k\rangle$ and the spectral radius $\rho$. The hyperparameter ranges searched and the resulting mean forecast
horizons for the different models are shown in Figs.~\ref{fig:lorenz_heatmap_esn}--\ref{fig:windmi_heatmap_esn}.
The best hyperparameters found for each system and architecture are
listed in Table~\ref{tab:hyperparameters}.

\begin{figure}[h!]
	\centering
    \includegraphics[width=\linewidth]{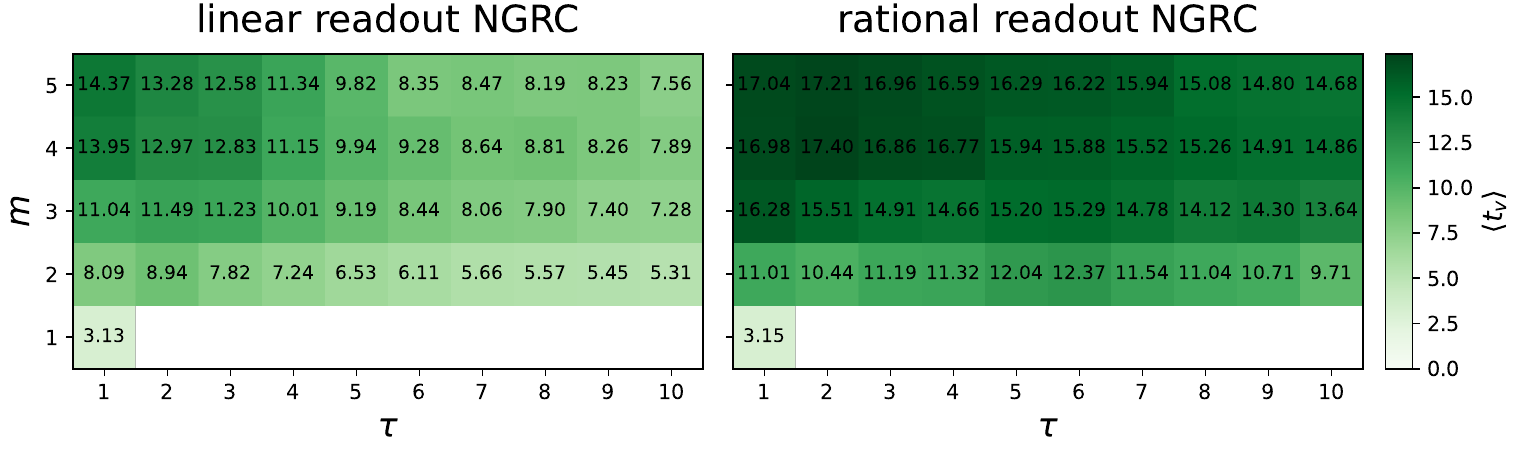}
    \caption{Hyperparameter optimization of an NGRC with $p=2$ forecasting the Lorenz
system. The heatmaps show the mean forecast horizon $\langle t_v \rangle$
(in Lyapunov times) for each combination of delay $\tau$
and embedding dimension $m$, with a linear readout (left) and a rational
readout (right). Each cell gives the best value found in a grid search
over the regularization parameters ($\beta$ for the linear readout,
$\beta_{\mathrm{num}}$ and $\beta_{\mathrm{den}}$ for the rational
readout), averaged over 100 independent combinations of training and test
trajectories.}
    \label{fig:lorenz_heatmap_ngrc}
\end{figure}

\begin{figure}[h!]
	\centering
    \includegraphics[width=\linewidth]{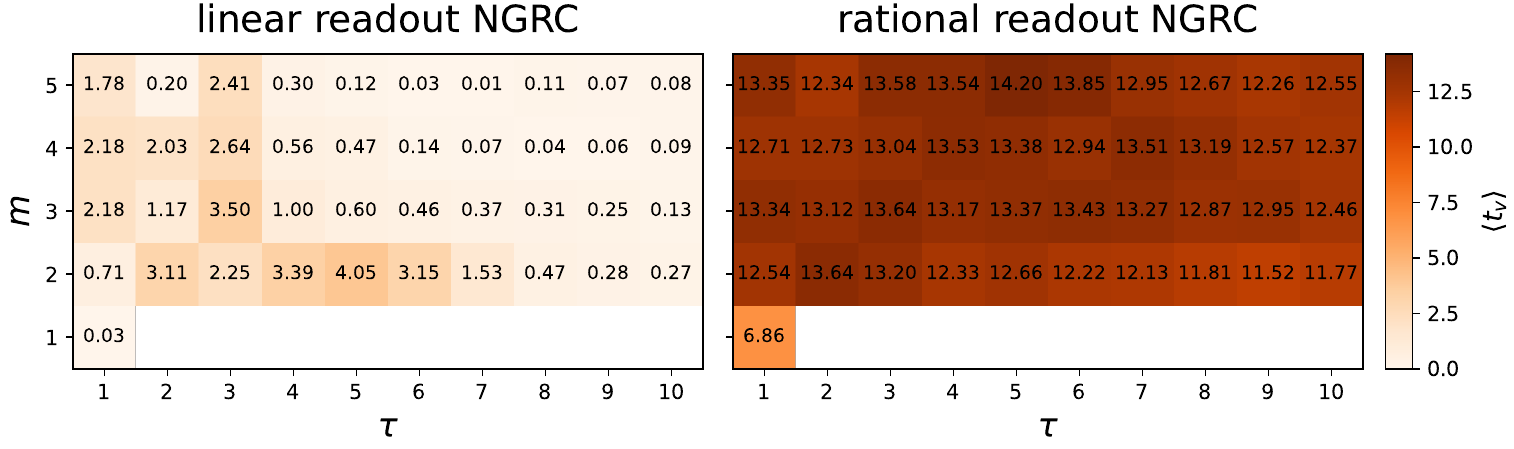}
        \caption{Hyperparameter optimization of an NGRC with $p=2$ forecasting the Rössler
system. The heatmaps show the mean forecast horizon $\langle t_v \rangle$
(in Lyapunov times) for each combination of delay $\tau$
and embedding dimension $m$, with a linear readout (left) and a rational
readout (right). Each cell gives the best value found in a grid search
over the regularization parameters ($\beta$ for the linear readout,
$\beta_{\mathrm{num}}$ and $\beta_{\mathrm{den}}$ for the rational
readout), averaged over 100 independent combinations of training and test
trajectories.}
    \label{fig:roessler_heatmap_ngrc}
\end{figure}

\begin{figure}[h!]
	\centering
    \includegraphics[width=\linewidth]{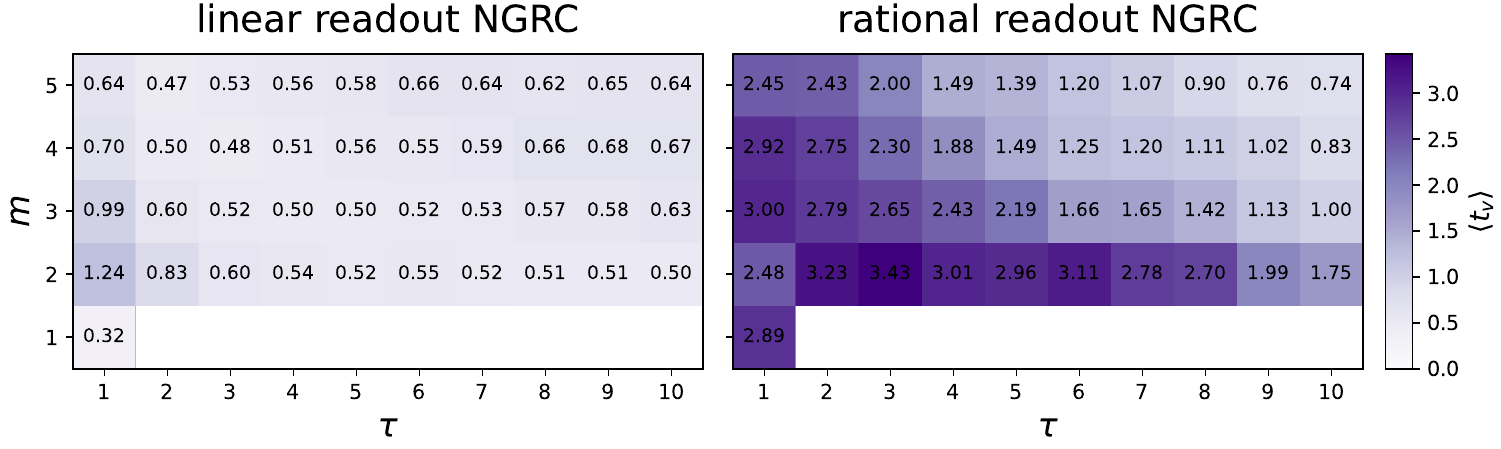}
        \caption{Hyperparameter optimization of an NGRC with $p=3$ forecasting the WINDMI
system. The heatmaps show the mean forecast horizon $\langle t_v \rangle$
(in Lyapunov times) for each combination of delay $\tau$
and embedding dimension $m$, with a linear readout (left) and a rational
readout (right). Each cell gives the best value found in a grid search
over the regularization parameters ($\beta$ for the linear readout,
$\beta_{\mathrm{num}}$ and $\beta_{\mathrm{den}}$ for the rational
readout), averaged over 100 independent combinations of training and test
trajectories.}
    \label{fig:windmi_heatmap_ngrc}
\end{figure}

\begin{figure}[h!]
	\centering
    \includegraphics[width=\linewidth]{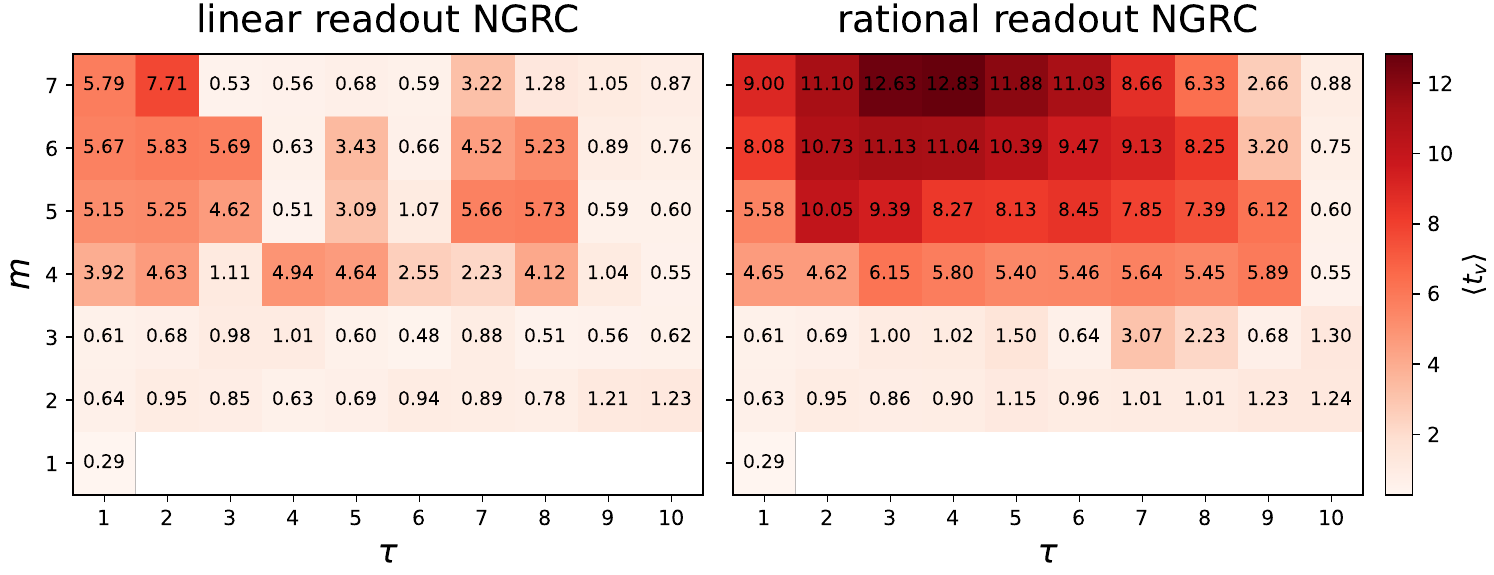}
    \caption{Hyperparameter optimization of an NGRC with $p=3$ forecasting the system of coupled Kerr cavities. The heatmaps show the mean forecast horizon $\langle t_v \rangle$
(in Lyapunov times) for each combination of delay $\tau$
and embedding dimension $m$, with a linear readout (left) and a rational
readout (right). Each cell gives the best value found in a grid search
over the regularization parameters ($\beta$ for the linear readout,
$\beta_{\mathrm{num}}$ and $\beta_{\mathrm{den}}$ for the rational
readout), averaged over 100 independent combinations of training and test
trajectories.}
    \label{fig:kerr_heatmap}
\end{figure}

\paragraph{NGRC}
The NGRC feature vector is determined by the time-delay embedding and the
polynomial dictionary. The embedding is characterized by the number $m$ of
time-delayed states and the delay spacing $\tau$ (in time steps), so that the
embedded vector $\mathbf{L}_m^\tau(\mathbf{x}_i)$ covers the past
$(m-1)\tau$ time and has dimension $dm$. The dictionary contains all unique
monomials of the entries of $\mathbf{L}_m^\tau(\mathbf{x}_i)$ up to the maximal
polynomial order $p$, together with a constant term, which gives a reservoir feature
vector of dimension $N+1=\binom{dm+p}{p}$. In contrast to the ESN, the NGRC
feature vector is fully deterministic. The NGRC is thus determined by $m$,
$\tau$ and $p$ (in this work fixed at $p=2$ or $p=3$). The hyperparameter ranges searched and the resulting mean forecast
horizons for the different models are shown in Figs.~\ref{fig:lorenz_heatmap_ngrc}--\ref{fig:windmi_heatmap_ngrc} and \ref{fig:kerr_heatmap}.
The best hyperparameters found for each system and architecture are
listed in Table~\ref{tab:hyperparameters}. In addition to the low-dimensional chaotic systems, NGRC is the architecture we use to compare linear and rational readouts on the high-dimensional system. The corresponding hyperparameter search, based on Bayesian optimization, is described in Sec.~\ref{sec:baysian_high_dim}.

\begin{figure}[h!]
	\centering
    \includegraphics[width=\linewidth]{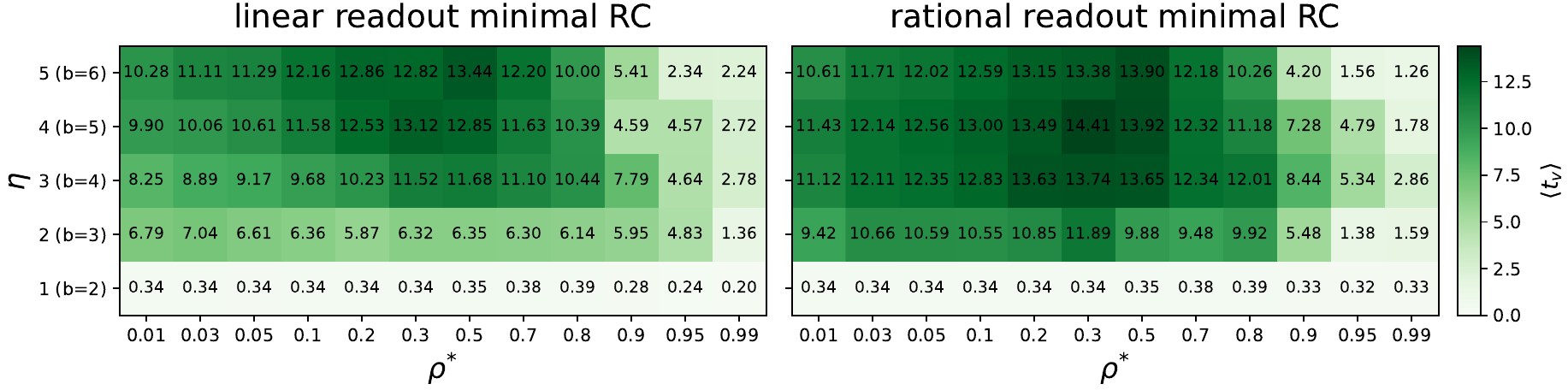}
    \caption{Hyperparameter optimization of a minimal RC forecasting the Lorenz
system. The heatmaps show the mean forecast horizon $\langle t_v \rangle$
(in Lyapunov times) as a function of the order $\eta$ and the spectral
radius $\rho^{*}$, with $b = \eta + 1$ fixed throughout, for a linear
readout (left) and a rational readout (right). Each cell gives the best
value found in a grid search over the regularization parameters ($\beta$
for the linear readout, $\beta_{\mathrm{num}}$ and $\beta_{\mathrm{den}}$
for the rational readout), averaged over 100 independent combinations of
training and test trajectories.}
    \label{fig:lorenz_heatmap_min}
\end{figure}

\begin{figure}[h!]
	\centering
    \includegraphics[width=\linewidth]{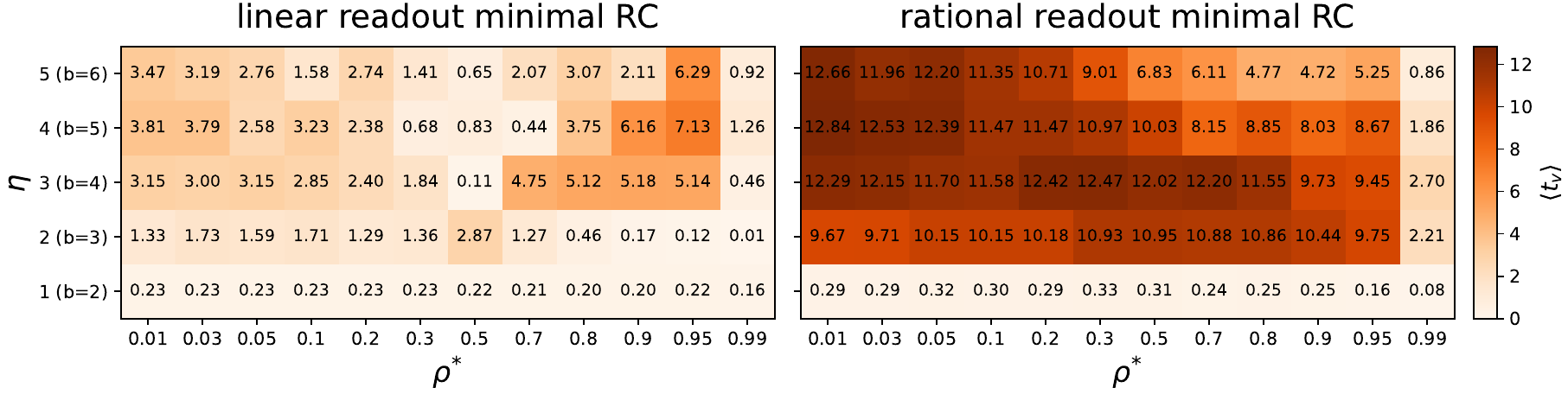}
    \caption{Hyperparameter optimization of a minimal RC forecasting the Rössler
system. The heatmaps show the mean forecast horizon $\langle t_v \rangle$
(in Lyapunov times) as a function of the order $\eta$ and the spectral
radius $\rho^{*}$, with $b = \eta + 1$ fixed throughout, for a linear
readout (left) and a rational readout (right). Each cell gives the best
value found in a grid search over the regularization parameters ($\beta$
for the linear readout, $\beta_{\mathrm{num}}$ and $\beta_{\mathrm{den}}$
for the rational readout), averaged over 100 independent combinations of
training and test trajectories.}
    \label{fig:roessler_heatmap_min}
\end{figure}

\begin{figure}[h!]
	\centering
    \includegraphics[width=\linewidth]{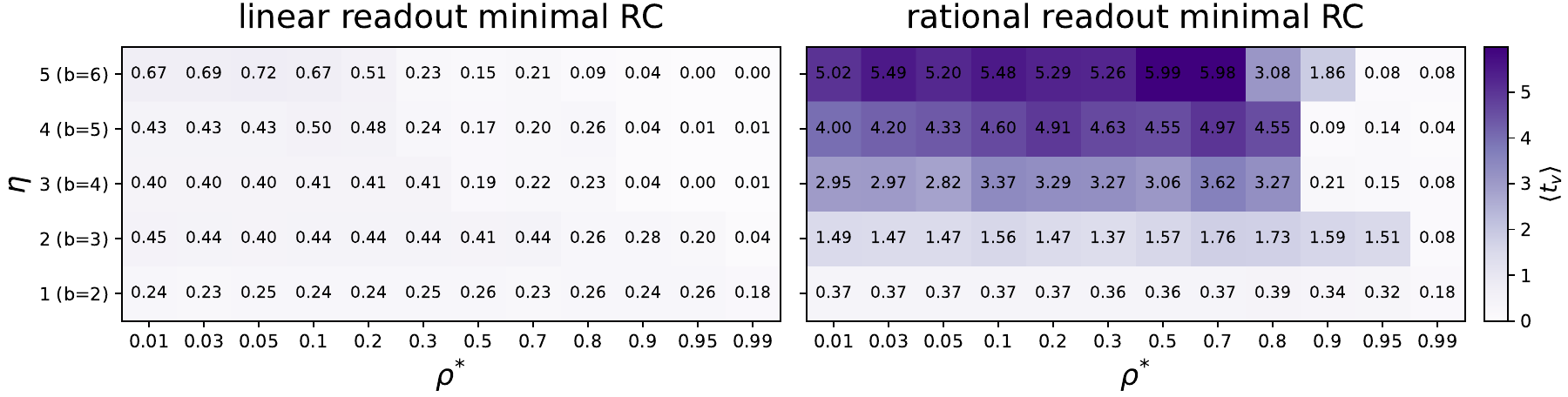}
    \caption{Hyperparameter optimization of a minimal RC forecasting the WINDMI
system. The heatmaps show the mean forecast horizon $\langle t_v \rangle$
(in Lyapunov times) as a function of the order $\eta$ and the spectral
radius $\rho^{*}$, with $b = \eta + 1$ fixed throughout, for a linear
readout (left) and a rational readout (right). Each cell gives the best
value found in a grid search over the regularization parameters ($\beta$
for the linear readout, $\beta_{\mathrm{num}}$ and $\beta_{\mathrm{den}}$
for the rational readout), averaged over 100 independent combinations of
training and test trajectories.}
    \label{fig:windmi_heatmap_min}
\end{figure}

\paragraph{Minimal RC}
The minimal RC is determined by the number $b$ of nodes per block, the
spectral radius $\rho^{*}<1$ of the block-diagonal reservoir matrix
$\mathbf{A}$, and the maximal power $\eta$ of the reservoir state used in the
feature vector. The block size $b$ sets the number of input weights $w_a$ per
feature and thus the reservoir dimension $N=n_f\,b$, $\rho^{*}$ sets how fast
the memory of past inputs decays, and $\eta$ sets the degree of nonlinearity,
giving a feature vector of dimension $\eta N$. Like the NGRC, the minimal RC
contains no randomness. In our experiments, the block size is coupled to the
nonlinearity as $b=\eta+1$. The hyperparameter ranges searched and the resulting mean forecast
horizons for the models are shown in Figs.~\ref{fig:lorenz_heatmap_min}--\ref{fig:windmi_heatmap_min}.
The best hyperparameters found for each system and architecture are
listed in Table~\ref{tab:hyperparameters}. In several cases the best configuration lies on the boundary of the scanned range (for example $m=7$ for the Kerr dimer and $\eta=5$ for the minimal RC), so that ``best'' refers to the predefined set of configurations.


\newpage


\begin{table}[htbp]
    \centering
    \begin{threeparttable}
    \begin{tabular*}{\linewidth}{@{\extracolsep{\fill}}llcccc}
        \toprule
        \multicolumn{6}{l}{\textbf{ESN}} \\
        System & Readout & $\langle k\rangle$ & $\rho$
               & $\beta$ / $\beta_{\mathrm{num}}$ & $\beta_{\mathrm{den}}$ \\
        \midrule
        \multirow{2}{*}{Lorenz}   & linear   & 20 & 0.6 & $10^{-11}$ & -- \\
                                  & rational & 20 & 0.6 & $10^{-10}$ & $10^{-12}$ \\
        \multirow{2}{*}{R\"ossler} & linear  & 3  & 0.1 & $10^{-2}$  & -- \\
                                  & rational & 8  & 0.3 & $10^{-11}$ & $10^{-11}$ \\
        \multirow{2}{*}{WINDMI}   & linear   & 3  & 1.3 & $10^{-12}$ & -- \\
                                  & rational & 12 & 0.5 & $10^{-11}$ & $10^{-12}$ \\
        \midrule
        \multicolumn{6}{l}{\textbf{NGRC}} \\
        System & Readout & $m$ & $\tau$
               & $\beta$ / $\beta_{\mathrm{num}}$ & $\beta_{\mathrm{den}}$ \\
        \midrule
        \multirow{2}{*}{Lorenz}   & linear   & 5 & 1 & $10^{-10}$ & -- \\
                                  & rational & 4 & 2 & $10^{-10}$ & $10^{-9}$ \\
        \multirow{2}{*}{R\"ossler} & linear  & 2 & 5 & $10^{-4}$  & -- \\
                                  & rational & 5 & 5 & $10^{-10}$ & $10^{-8}$ \\
        \multirow{2}{*}{WINDMI}   & linear   & 2 & 1 & $10^{-2}$  & -- \\
                                  & rational & 2 & 3 & $10^{-4}$  & $10^{-7}$ \\
        \multirow{2}{*}{Kerr}     & linear   & 7 & 2 & $10^{-7}$  & -- \\
                                  & rational & 7 & 4 & $10^{-10}$ & $10^{-9}$ \\
        \midrule
        \multicolumn{6}{l}{\textbf{Minimal RC}} \\
        System & Readout & $\eta$ & $\rho^{*}$
               & $\beta$ / $\beta_{\mathrm{num}}$ & $\beta_{\mathrm{den}}$ \\
        \midrule
        \multirow{2}{*}{Lorenz}   & linear & 5 & 0.5  & $10^{-9}$ & -- \\
                                  & rational        & 4 & 0.3  & $10^{-9}$ & $10^{-8}$ \\
        \multirow{2}{*}{R\"ossler} & linear         & 4 & 0.95 & $10^{-4}$ & -- \\
                                  & rational        & 4 & 0.01 & $10^{-8}$ & $10^{-9}$ \\
        \multirow{2}{*}{WINDMI}   & linear          & 5 & 0.05 & $10^{1}$  & -- \\
                                  & rational        & 5 & 0.5  & $10^{-5}$ & $10^{-7}$ \\
        \bottomrule
    \end{tabular*}
            \caption{Hyperparameters of the best models used for forecasting the low-dimensional systems, for each
    system, architecture and readout. For the linear readout, the single
    regularization parameter $\beta$ is listed in the $\beta_{\mathrm{num}}$
    column. For the NGRC, the maximal polynomial order of the features is
    $p=2$ for the Lorenz and R\"ossler systems and $p=3$ for the WINDMI and
    Kerr systems.}
    \label{tab:hyperparameters}
    \end{threeparttable}
\end{table}
\clearpage
\subsection{Dynamical systems}
All low-dimensional chaotic systems are integrated with adaptive Runge--Kutta methods as
implemented in SciPy~\cite{virtanen2020scipy}.
The solution is evaluated at the
sampling times $t_i = i\,\Delta t$; the equations of motion and their parameters are listed below. The
high-dimensional example, the Kuramoto--Sivashinsky equation, is integrated
with a dedicated stiff solver and treated separately at the end of this
section.

\begin{figure}[h!]
	\centering
    \includegraphics[width=\linewidth]{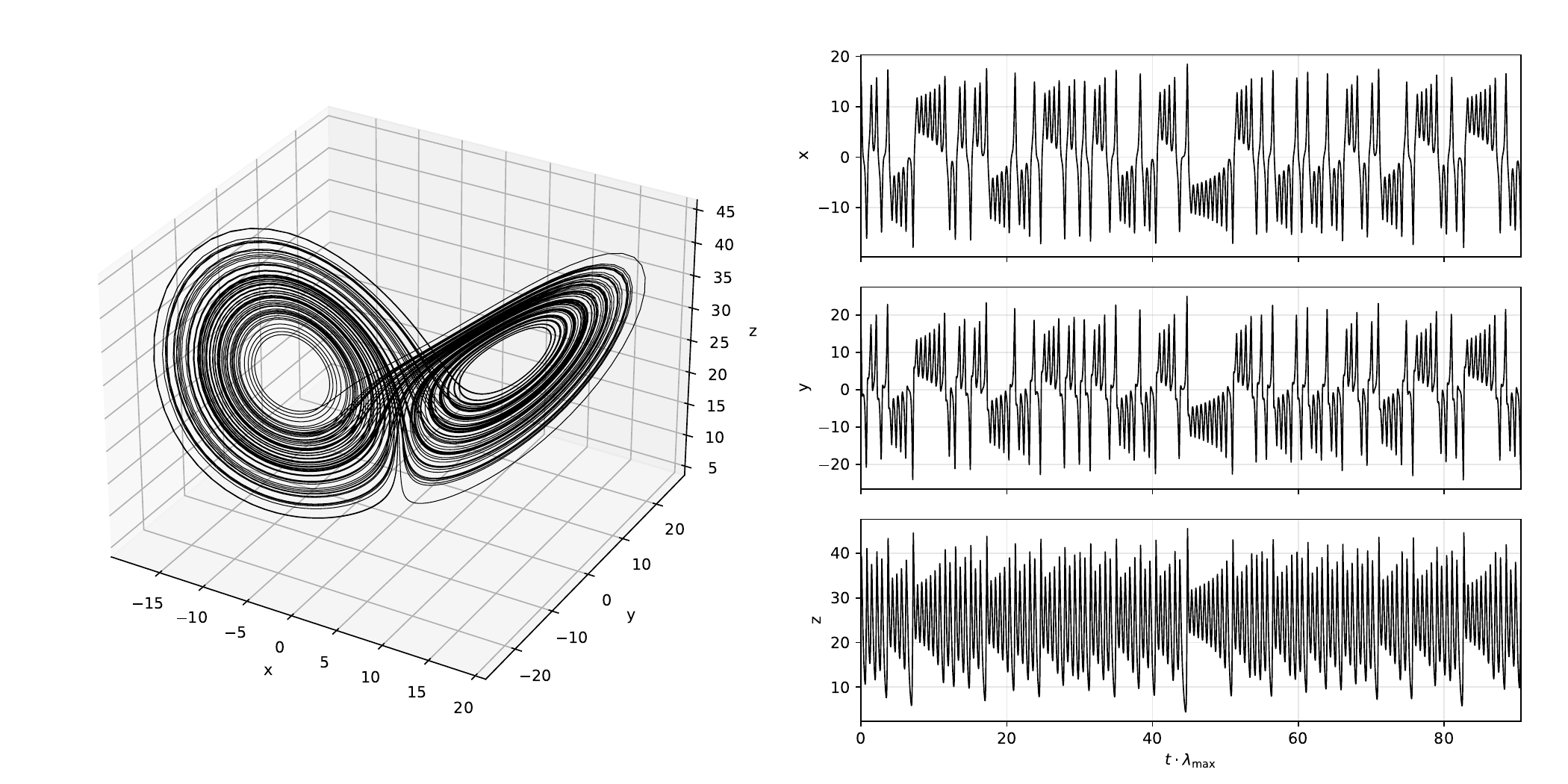}
        \caption{Lorenz system. Left: chaotic attractor in the three-dimensional phase space.
  Right: time series of the individual components $x$, $y$ and $z$ versus time in units of
  Lyapunov times, $t\cdot\lambda_{\max}$, with $\lambda_{\max}=0.9056$. }
    \label{fig:lorenz_example}
\end{figure}

\paragraph{Lorenz system.}
The Lorenz system~\cite{lorenz1963deterministic},
\begin{equation}
    \dot{x} = \sigma (y - x), \qquad
    \dot{y} = x(\rho - z) - y, \qquad
    \dot{z} = xy - \beta z,
    \label{eq:lorenz}
\end{equation}
is used with the standard parameters $\sigma = 10$, $\rho = 28$ and
$\beta = 8/3$, for which it is chaotic with largest Lyapunov exponent
$\lambda_{\max} \approx 0.9056$~\cite{sprott2003chaos}. The time series is
sampled with $\Delta t = 0.01$. A representative trajectory of the Lorenz system, together with the time evolution of
its components in units of Lyapunov times, is shown in Fig.~\ref{fig:lorenz_example}.

\begin{figure}[h!]
	\centering
    \includegraphics[width=\linewidth]{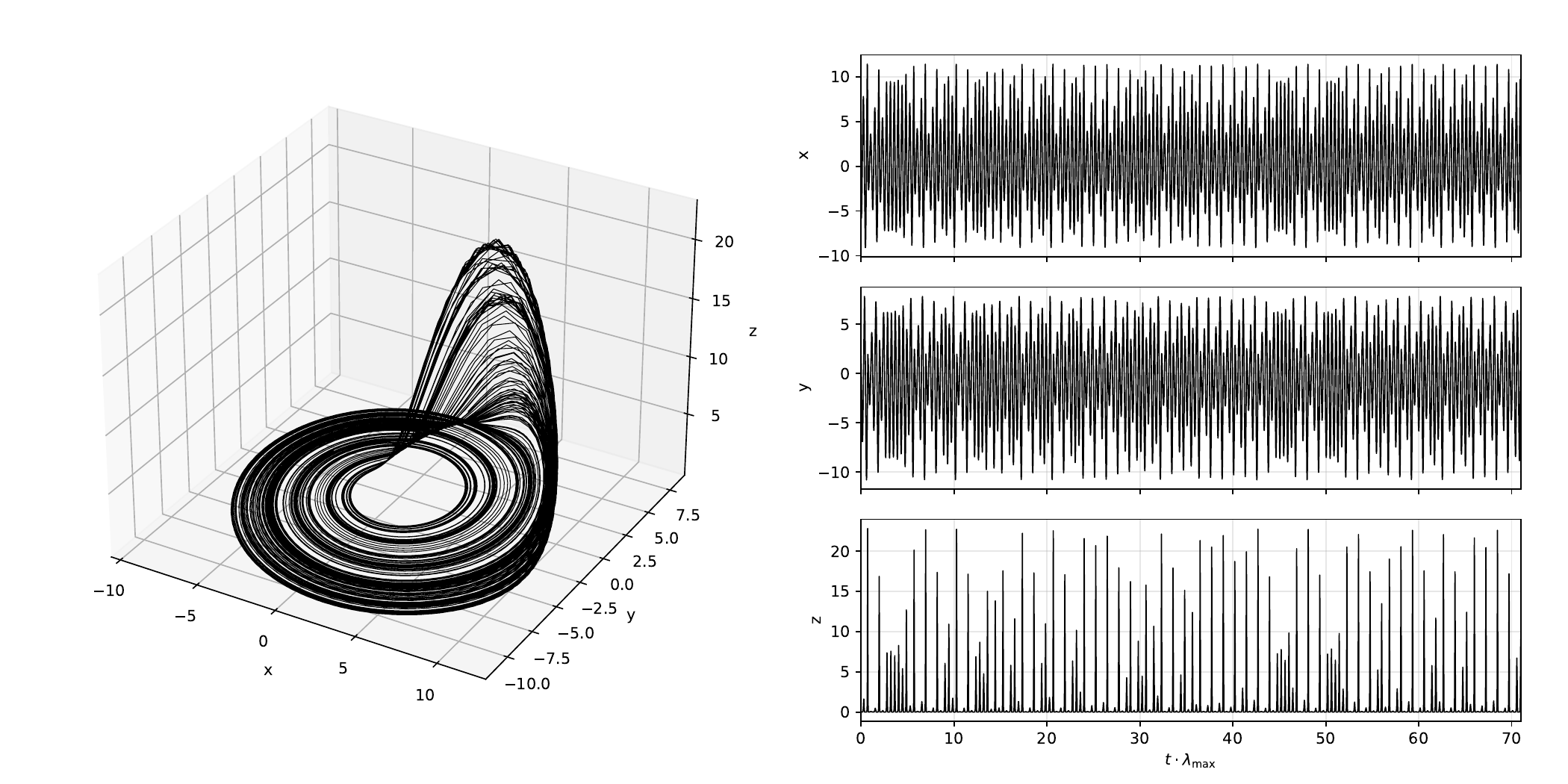}
        \caption{R\"ossler system. Left: chaotic attractor in the three-dimensional phase space.
  Right: time series of the individual components $x$, $y$ and $z$ versus
  $t\cdot\lambda_{\max}$, with $\lambda_{\max}=0.0714$. }
    \label{fig:roessler_example}
\end{figure}

\paragraph{R\"ossler system.}
The R\"ossler system~\cite{roessler1976equation},
\begin{equation}
    \dot{x} = -y - z, \qquad
    \dot{y} = x + a y, \qquad
    \dot{z} = b + z(x - c),
    \label{eq:roessler}
\end{equation}
is used with $a = b = 0.2$ and $c = 5.7$, for which it is chaotic with
largest Lyapunov exponent $\lambda_{\max} \approx 0.0714$~\cite{sprott2003chaos}.
The time series is sampled with $\Delta t = 0.1$. A representative trajectory of the Rössler system, together with the time evolution of
its components in units of Lyapunov times, is shown in Fig.~\ref{fig:roessler_example}.

\begin{figure}[h!]
	\centering
    \includegraphics[width=\linewidth]{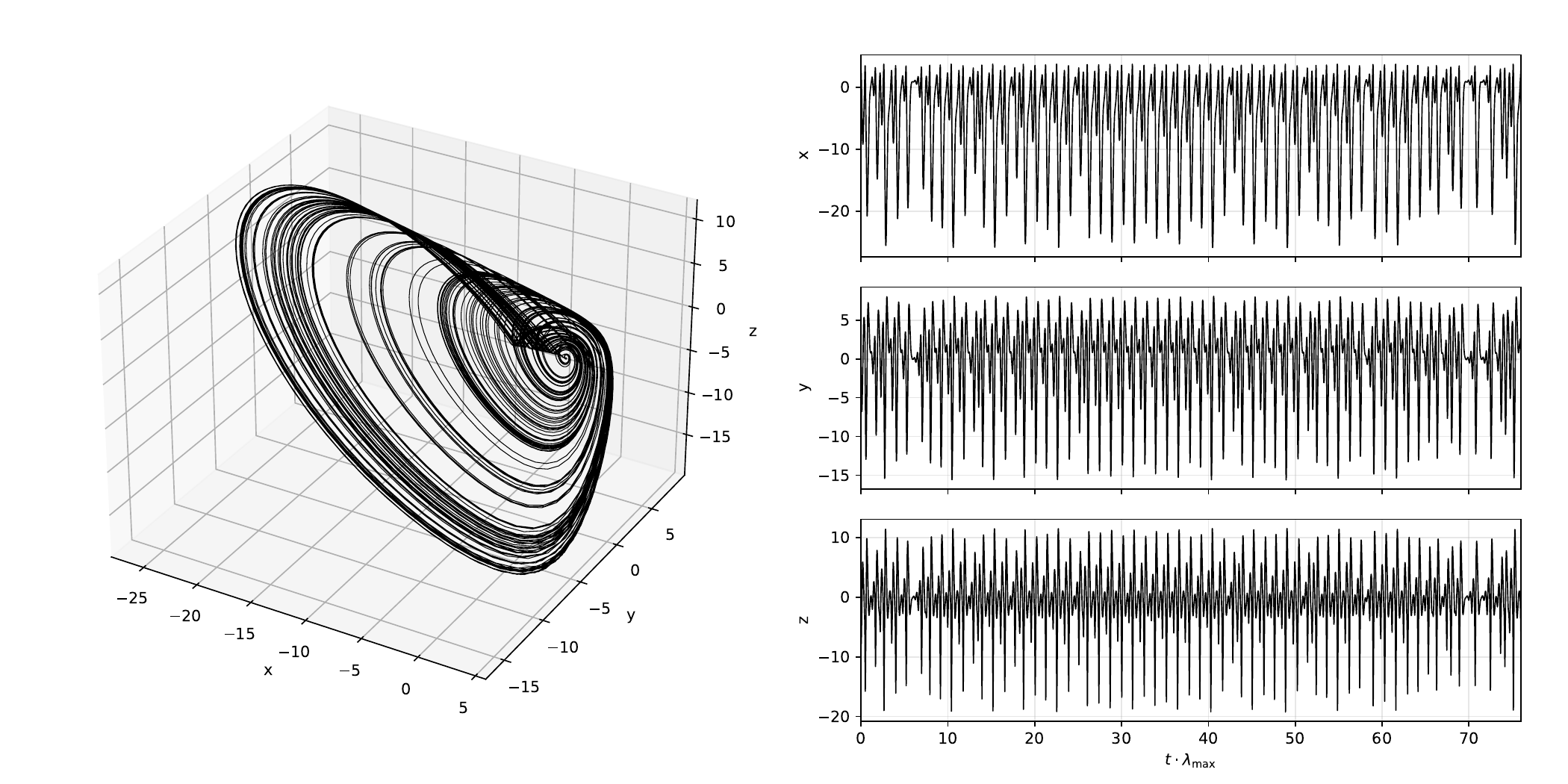}
        \caption{WINDMI system. Left: chaotic attractor in the three-dimensional phase space.
  Right: time series of the individual components $x$, $y$ and $z$ versus
  $t\cdot\lambda_{\max}$, with $\lambda_{\max}=0.0755$.}
    \label{fig:windmi_example}
\end{figure}

\paragraph{WINDMI system.}
The WINDMI system~\cite{sprott2003chaos},
\begin{equation}
    \dot{x} = y, \qquad
    \dot{y} = z, \qquad
    \dot{z} = -a z - y + b - e^{x},
    \label{eq:windmi}
\end{equation}
is used with $a = 0.7$ and $b = 2.5$, for which it is chaotic with largest
Lyapunov exponent $\lambda_{\max} \approx 0.0755$~\cite{sprott2003chaos}.
The time series is sampled with $\Delta t = 0.1$. A representative trajectory of the WINDMI system, together with the time evolution of
its components in units of Lyapunov times, is shown in Fig.~\ref{fig:windmi_example}.

\begin{figure}[h!]
	\centering
    \includegraphics[width=\linewidth]{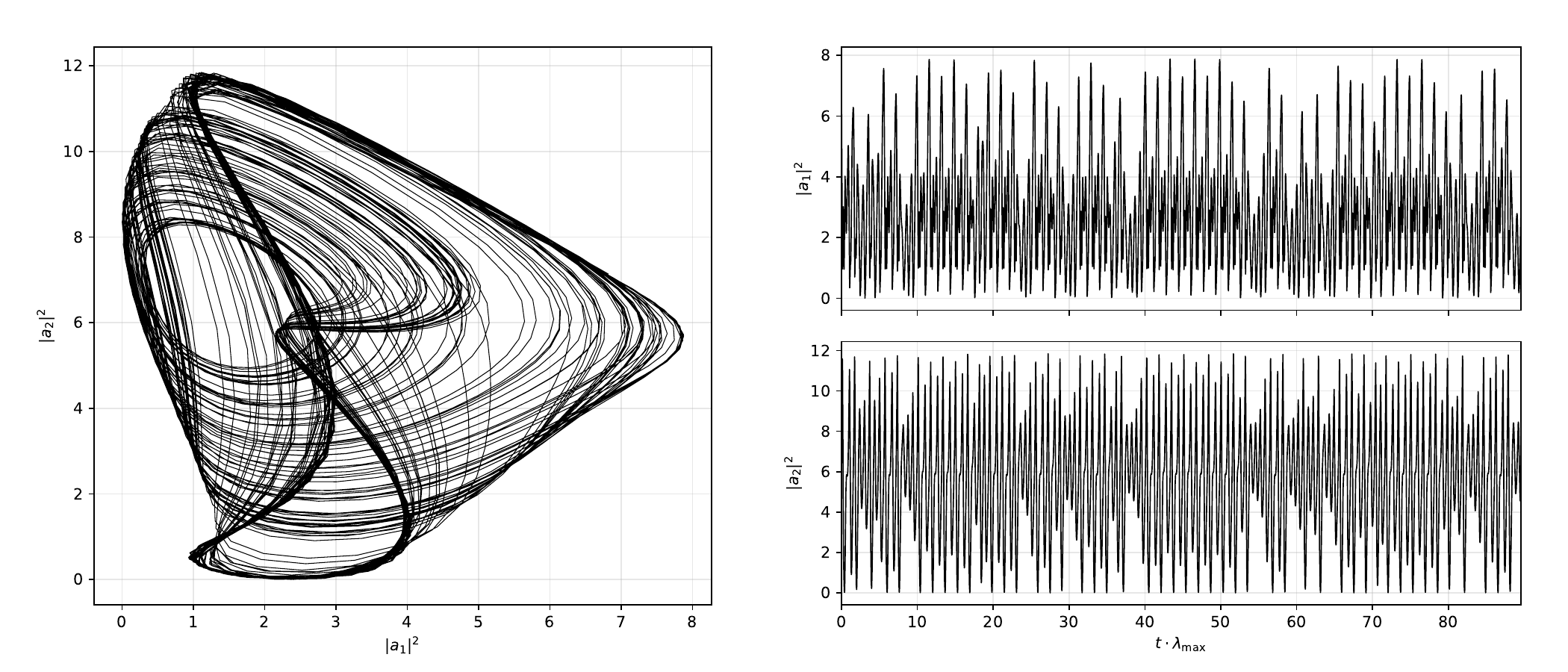}
        \caption{Kerr system. Left: projection of the chaotic attractor onto the plane of the two observed intensities $|a_1|^2$ and $|a_2|^2$.
  Right: time series of the individual components $|a_1|^2$ and $|a_2|^2$ versus
  $t\cdot\lambda_{\max}$, with $\lambda_{\max}=0.448$.}
    \label{fig:kerr_example}
\end{figure}

\paragraph{Kerr dimer.}
Furthermore, we consider two coupled, driven-dissipative
Kerr cavities~\cite{yelosarrion2022selfpulsing, maes2009selfpulsing} with complex field amplitudes $a_1$ and $a_2$, of
which only the first is coherently driven:
\begin{equation}
\begin{aligned}
    \dot{a}_1 &= (i\Delta - 1)\,a_1 - i|a_1|^2 a_1 + iJ a_2 + F, \\
    \dot{a}_2 &= (i\Delta - 1)\,a_2 - i|a_2|^2 a_2 + iJ a_1 .
\end{aligned}
\label{eq:kerr}
\end{equation}
Here time is measured in units of the inverse cavity decay rate, $\Delta$ is
the detuning of the cavities from the drive, $J$ the coupling between them and $F$ the 
drive amplitude. We use $\Delta = 8$, $J = 4$ and $F = 7$, for which the system
is multistable: depending on the initial condition it settles on a steady
state, a periodic orbit or a chaotic attractor. We only use trajectories on the
chaotic attractor, for which we obtain $\lambda_{\max} \approx 0.448$ using the governing equations. The observed quantities are the two intracavity intensities
$|a_1|^2$ and $|a_2|^2$, sampled with $\Delta t = 0.05$. A representative trajectory of the Kerr system's intensities, together with the time evolution of
its individual intensities in units of Lyapunov times, is shown in Fig.~\ref{fig:kerr_example}.

\paragraph{Kuramoto--Sivashinsky equation.}
As a high-dimensional example, we consider the Kuramoto--Si\-va\-shin\-sky
equation~\cite{kuramoto1976persistent, sivashinsky1977nonlinear},
\begin{equation}
    \partial_t u = -\partial_x^2 u - \partial_x^4 u - u\,\partial_x u ,
    \label{eq:ks}
\end{equation}
for a scalar field $u(x,t)$ on a periodic domain $x \in [0, L)$. We use
$L = 100$, for which we obtain $\lambda_{\max} \approx 0.089$. Because the
equation is stiff, it is not integrated with the Runge--Kutta methods above,
but pseudo-spectrally on $288$ grid points with the fourth-order
exponential time-differencing Runge--Kutta scheme. 
The field is sampled with $\Delta t = 0.25$ and observed on a coarser
grid of $72$ points.


\clearpage
\section{\label{sec:baysian_high_dim}Hyperparameter optimization for the high-dimensional system}
The architecture hyperparameters of the local NGRC are scanned on a full grid:
the number of delay steps $m \in \{1,\dots,5\}$, the delay
$\tau \in \{1,\dots,10\}$ and the neighborhood size $l \in \{2,\dots,6\}$.
Both readouts use polynomial features up to second order, and a single readout
is shared by all sites and trained on all of them jointly. For each
combination $(m,\tau,l)$, only the regularization parameters are optimized:
$\beta$ for the linear readout, and $\beta_\mathrm{num}$ and
$\beta_\mathrm{den}$ for the rational readout, each on a logarithmic scale in
$[10^{-20},10^{5}]$. The optimization proceeds in two stages.

\paragraph{Stage 1: Scan of the architecture parameters.}
Training and test data are drawn from a pool of independent KS trajectories.
One trajectory is drawn at random for training (its first $16{,}000$ steps),
and $100$ further, distinct trajectories for testing. This split is drawn once
and is identical for every combination $(m,\tau,l)$ and for both readouts. For
a given set of regularization parameters, the readout is fitted to the
training trajectory, and the model is run autonomously on each test
trajectory. The
objective is the mean forecast horizon over the $100$ test trajectories.

The optimization starts from $20$ initial points placed by a Latin hypercube
in the logarithmic parameter space (one-dimensional for the linear readout,
two-dimensional for the rational one): each parameter range is divided into
$20$ intervals of equal width that each contain exactly one point, so every
regularization parameter is sampled at $20$ distinct values across its whole
range. A Gaussian-process-based Bayesian optimizer~\cite{snoek2012practical} (implemented in Optuna~\cite{akiba2019optuna}) then
proposes further points, $75$ evaluations in total. Both readouts
receive the same number of initial points and the same total budget. For
every combination and readout, the optimization is repeated with $10$
independent optimizer seeds while the data split stays fixed, and each
combination is ranked by the best value over these repetitions.

\paragraph{Stage 2: Refinement with several training trajectories.}
In stage~1, every combination is optimized with a single training trajectory,
so its optimal regularization, and possibly its rank among the combinations,
can depend on that particular trajectory. To counteract this overfitting of
the hyperparameters, the $20$ best combinations of each readout from stage~1
are optimized again with an objective that averages over several training
trajectories. Here, $m$, $\tau$ and $l$ are kept fixed, and only the
regularization parameters are optimized with the same Bayesian optimization.
Instead of a single training trajectory, $20$ training trajectories (each
$16{,}000$ steps) and $100$ test trajectories are drawn from the pool, all of
them distinct and independent of the stage-1 split. The test trajectories are
divided into $20$ groups of $5$, and the model trained on each training
trajectory forecasts the trajectories of its own group; the objective is the
forecast horizon averaged over all $100$ forecasts. Each optimization uses
$100$ evaluations, starting from $20$ Latin-hypercube points, and is repeated
with 10 independent seeds, of which the best is kept. Both readouts are
treated identically with $100$ evaluations in total. 

\paragraph{Final selection.}
To assess how reliably the Bayesian optimization finds the optimum of a
combination $(m,\tau,l)$, every combination was optimized with ten
independent optimizer seeds (different initial designs and sampler seeds) on
the same data, in both stages. For each combination we compare the best
forecast horizons reached by the individual seeds. Both stages show a similar
picture. For the linear readout the seeds agree closely: the median spread
between the best and the worst seed is below one time step and the largest
below five steps. For the rational readout, with its two regularization
parameters, the seeds typically agree within one to two time steps, but
individual seeds occasionally end well below the optimum of their
combination, by up to $36$ time steps in the first and $13$ time steps in the
second stage. The larger spread between seeds shows that the two-dimensional search over
$(\beta_{\mathrm{num}},\beta_{\mathrm{den}})$ is harder than the
one-dimensional search over $\beta$. Any remaining shortfall of the
optimization is therefore expected to be larger for the rational readout,
and would thus understate rather than overstate its advantage in the
evaluation on independent trajectories.

For each readout, the combination $(m,\tau,l)$ with the highest stage-2 objective is selected; for both readouts this is $m=5$, $\tau=2$ and $l=6$. Since the regularization maxima are flat, we pick the regularization from within this maximum: $\beta=1.42$ for the linear readout and $\beta_{\mathrm{num}}=4.65\times10^{-2}$, $\beta_{\mathrm{den}}=1.23$ for the rational readout. The selected configuration is then evaluated on $100$ new pairs of training
and test trajectories that were used in neither stage. This evaluation of the optimized models is presented in the main text. It is worth noting that all seeds evaluated in stage 2 with a rational readout significantly outperform those with a linear readout in short-term forecasting.

\section{Supplementary results}
\begin{figure}[h!]
	\centering
    \includegraphics[width=\linewidth]{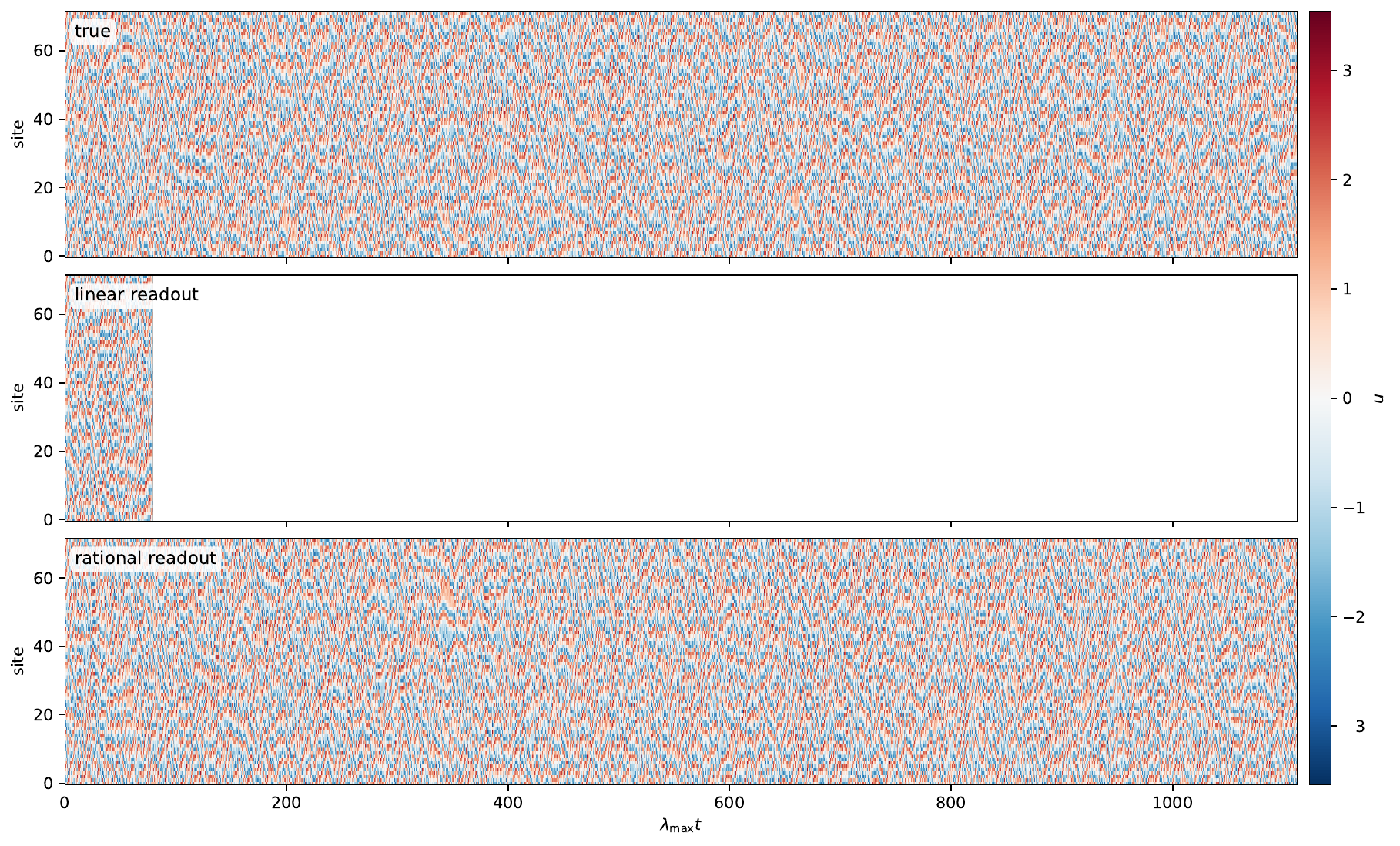}
    \caption{Space-time plot of the full 50,000-step rollout of the true trajectory (top), and the predictions from the linear readout (middle) and the rational readout (bottom), for a representative test run of forecasting the KS system (presented in the main text). The linear readout prediction diverges, exhibiting blow-up behavior and leaving the chaotic attractor (shown by the region where no data is plotted over time) while the rational readout remains confined to the attractor.}
    \label{fig:high_dim}
\end{figure}

The mean forecast horizons for the best-performing models on the three-dimensional systems are reported in Table~\ref{tab:fh}, while their climate reproduction results are presented in Table~\ref{tab:climate}. Figure~\ref{fig:high_dim} shows the full 50,000-step rollout of a representative forecast (also featured in the main text) of the KS system using the best models for each readout, including the divergent behavior of the model with a linear readout.
\begin{table}[htbp]
    \centering
    
    \begin{tabular*}{\linewidth}{@{\extracolsep{\fill}}llcc}
        \toprule
        Architecture & System & Linear readout & Rational readout \\
        \midrule
        \multirow{3}{*}{ESN}
            & Lorenz   & $13.15 \pm 1.86$ & $14.74 \pm 1.94$ \\
            & Rössler  & $1.74 \pm 0.99$  & $14.78 \pm 2.20$ \\
            & WINDMI   & $4.00 \pm 2.93$  & $12.99 \pm 3.97$ \\
        \midrule
        \multirow{3}{*}{NGRC}
            & Lorenz   & $14.31 \pm 1.48$ & $17.33 \pm 1.69$ \\
            & Rössler  & $3.98 \pm 1.45$  & $14.00 \pm 2.11$ \\
            & WINDMI   & $1.26 \pm 0.48$  & $4.01 \pm 1.78$  \\
        \midrule
        \multirow{3}{*}{Minimal RC}
            & Lorenz   & $12.82 \pm 2.82$ & $14.16 \pm 1.73$ \\
            & Rössler  & $7.01 \pm 1.85$  & $13.16 \pm 2.48$ \\
            & WINDMI   & $0.77 \pm 0.33$  & $5.63 \pm 2.28$  \\
        \bottomrule
    \end{tabular*}
        \caption{\label{tab:fh}Forecasting performance of the best models (hyperparameters in
Table~\ref{tab:hyperparameters}) with linear and rational readout for the three-dimensional chaotic systems. Shown
is the mean forecast horizon $\langle t_v\rangle$ in Lyapunov times
($\pm$ standard deviation) over 100 new, independent combinations of training
and test trajectories.}
\end{table}

\begin{table*}[htbp]
    \centering
    \small
    \setlength{\tabcolsep}{7pt}
    \begin{tabular*}{\linewidth}{@{\extracolsep{\fill}}llcccc@{\hspace{1.5em}}}
        \toprule
        & & \multicolumn{2}{c}{$\lambda_{\max}$} & \multicolumn{2}{c}{$\nu$} \\
        \cmidrule(lr){3-4} \cmidrule(lr){5-6}
        System & Model & Linear & Rational & Linear & Rational \\
        \midrule
        \multirow{4}{*}{Lorenz}
            & Ground truth & \multicolumn{2}{c}{$0.834 \pm 0.015$} & \multicolumn{2}{c}{$2.077 \pm 0.019$} \\
            \cmidrule(lr){2-6}
            & ESN          & $0.832 \pm 0.014$ & $0.836 \pm 0.012$ & $2.077 \pm 0.019$ & $2.078 \pm 0.018$ \\
            & NGRC         & $0.835 \pm 0.014$ & $0.840 \pm 0.013$ & $2.079 \pm 0.018$ & $2.083 \pm 0.018$ \\
            & Minimal RC   & $0.836 \pm 0.021$\rlap{\textsuperscript{(96)}} & $0.835 \pm 0.013$ & $2.080 \pm 0.021$\rlap{\textsuperscript{(96)}} & $2.082 \pm 0.017$ \\
        \midrule
        \multirow{4}{*}{Rössler}
            & Ground truth & \multicolumn{2}{c}{$0.062 \pm 0.003$} & \multicolumn{2}{c}{$1.846 \pm 0.044$} \\
            \cmidrule(lr){2-6}
            & ESN          & $0.037 \pm 0.024$\rlap{\textsuperscript{(11)}} & $0.062 \pm 0.003$ & $1.694 \pm 0.178$\rlap{\textsuperscript{(11)}} & $1.849 \pm 0.043$ \\
            & NGRC         & $0.063 \pm 0.003$ & $0.062 \pm 0.003$ & $1.861 \pm 0.045$ & $1.848 \pm 0.045$ \\
            & Minimal RC   & $0.062 \pm 0.003$ & $0.062 \pm 0.003$ & $1.861 \pm 0.043$ & $1.850 \pm 0.045$ \\
        \midrule
        \multirow{4}{*}{WINDMI}
            & Ground truth & \multicolumn{2}{c}{$0.061 \pm 0.003$} & \multicolumn{2}{c}{$1.895 \pm 0.018$} \\
            \cmidrule(lr){2-6}
            & ESN          & $0.061 \pm 0.003$\rlap{\textsuperscript{(73)}} & $0.061 \pm 0.002$ & $1.891 \pm 0.037$\rlap{\textsuperscript{(73)}} & $1.892 \pm 0.020$ \\
            & NGRC         & -- & $0.060 \pm 0.007$\rlap{\textsuperscript{(99)}} & -- & $1.886 \pm 0.043$\rlap{\textsuperscript{(99)}} \\
            & Minimal RC   & $0.050 \pm 0.017$\rlap{\textsuperscript{(25)}} & $0.062 \pm 0.003$ & $1.811 \pm 0.077$\rlap{\textsuperscript{(25)}} & $1.900 \pm 0.018$ \\
        \bottomrule
    \end{tabular*}
    \caption{Long-term statistical properties of the trajectories predicted by
the best models with linear and rational readout for the three-dimensional chaotic systems: the largest Lyapunov
exponent $\lambda_{\max}$ and the correlation dimension $\nu$, given as
mean $\pm$ standard deviation over 100 new, independent combinations of
training and test trajectories. Only predictions that remain chaotic are
included. Where fewer than 100 predictions remain chaotic, their number
is given as a superscript, and ``--'' indicates that none did. Ground-truth
values are computed from trajectories of the true systems.}
    \label{tab:climate}
\end{table*}

\section{Loss function}\label{sec:loss_function}
We denote the readout's prediction by
$\hat y_{j,i}\coloneqq\hat f_j(\bar{\mathbf r}_i)$; with the target
$y_{j,i}=\Delta x_{j,i}$ defined in the main text, both refer to the
increment rather than the state itself (for the KS system the target is the next state; nothing below depends on this choice). For a fixed output dimension $j$
we drop the index and write $y_i$, $\hat y_i$, $\mathbf a$ and $\mathbf c$. The rational readout,
Eq.~\eqref{eq:pade-readout} of the main text, then predicts
\begin{equation}
    \hat y_i = \frac{P(\bar{\mathbf{r}}_i)}{Q(\mathbf{r}_i)},
    \qquad
    P(\bar{\mathbf{r}}_i)=\mathbf{a}^{\mathsf T}\bar{\mathbf{r}}_i,
    \qquad
    Q(\mathbf{r}_i)=1+\mathbf{c}^{\mathsf T}\mathbf{r}_i .
    \label{eq:rational_readout}
\end{equation}
Minimizing the output error $\sum_i(\hat y_i-y_i)^2$ directly is a
nonlinear problem in $\mathbf{c}$ and would require iterative
optimization. Instead, we multiply the model equation
$y_i\approx P(\bar{\mathbf{r}}_i)/Q(\mathbf{r}_i)$ by $Q(\mathbf{r}_i)$,
which gives a residual that is linear in all parameters,
\begin{equation}
    e_i = P(\bar{\mathbf{r}}_i)-y_i\,Q(\mathbf{r}_i)
        = \mathbf{a}^{\mathsf T}\bar{\mathbf{r}}_i
          - y_i\,\mathbf{c}^{\mathsf T}\mathbf{r}_i - y_i ,
\end{equation}
and minimize the ridge-regularized sum of its squares,
\begin{equation}
    \mathcal{L}_{\mathrm{lin}}(\mathbf{a},\mathbf{c})
    = \sum_{i=1}^{T} e_i^2
    + \beta_{\mathrm{num}}\lVert\mathbf{a}\rVert^2
    + \beta_{\mathrm{den}}\lVert\mathbf{c}\rVert^2 .
    \label{eq:linearized_loss}
\end{equation}
This is a standard ridge regression problem in
$\boldsymbol\theta=(\mathbf{a};\mathbf{c})$, whose closed-form solution is Eq.~\eqref{eq:pade-solve} of the main text.

Factoring out $Q$ shows that Eq.~\eqref{eq:linearized_loss} is not the
mean squared error of the prediction but a weighted version of it,
\begin{equation}
    \mathcal{L}_{\mathrm{lin}}
    = \sum_{i=1}^{T} Q(\mathbf{r}_i)^2\,\bigl(\hat y_i-y_i\bigr)^2
    + \beta_{\mathrm{num}}\lVert\mathbf{a}\rVert^2
    + \beta_{\mathrm{den}}\lVert\mathbf{c}\rVert^2 ,
    \label{eq:weighted_mse}
\end{equation}
in which each sample is weighted by the squared denominator that the model
itself chooses.
Prediction errors in regions where $|Q|$ is small are down-weighted, so the
fit can reduce the loss by shrinking $Q$ locally instead of improving the
prediction. The penalty $\beta_{\mathrm{den}}\lVert\mathbf{c}\rVert^2$ partially
counteracts this by pulling $\mathbf{c}$ towards $\mathbf{0}$, and hence
$Q$ towards $1$, but it does not remove the weighting. Improvements from the literature that address this bias are discussed as
possible future extensions of this learning paradigm in RC in the
conclusion and outlook of the main text. Despite this bias, the single linear solve yields rational readouts with
improved forecast horizons in the presented examples (see main text).
\clearpage
\bibliographystyle{unsrt}  
\bibliography{references}